\pdfoutput=1
\documentclass[11pt]{article}
\usepackage[preprint]{acl} 
\usepackage{iftex}
\usepackage[T1]{fontenc}
\usepackage[varl,noupquote]{inconsolata}
\usepackage{times}
\renewcommand{\ttdefault}{zi4}
\usepackage{latexsym}
\ifPDFTeX
  \usepackage[utf8]{inputenc}
\fi
\usepackage{microtype}
\usepackage{graphicx}
\usepackage{amsmath,amssymb}
\usepackage{booktabs,multirow,placeins}
\usepackage{algorithm,algpseudocode}
\usepackage{tikz}
\usepackage{pgfplots}
\usepackage[table]{xcolor}
\pgfplotsset{compat=1.18}
\usetikzlibrary{arrows.meta}
\definecolor{casehit}{HTML}{285484}
\definecolor{casemiss}{HTML}{BA4B24}
\newcommand{\caseHit}[1]{%
  \draw[casehit,line width=1.2pt,preaction={draw=white,line width=2.4pt}]
    (#1) circle[radius=2.7pt];}
\newcommand{\caseMiss}[1]{%
  \begin{scope}[shift={(#1)}]
    \draw[casemiss,line width=1.2pt,line cap=round,preaction={draw=white,line width=2.4pt}]
      (-2.1pt,-2.1pt) -- (2.1pt,2.1pt) (-2.1pt,2.1pt) -- (2.1pt,-2.1pt);
  \end{scope}}
\newcommand{\caseHeading}[1]{{\fontfamily{zi4}\upshape\bfseries\fontsize{9}{10.5}\selectfont #1}}
\newcommand{\casePanel}[6]{%
  \begin{tikzpicture}[every node/.style={outer sep=0pt}]
    \node[anchor=north west,inner sep=0pt] (screen) at (0,0)
      {\includegraphics[width=\linewidth]{figures/cases/evidence/#1.png}};
    \pgfmathsetlengthmacro{\casePixel}{\linewidth/(#4-#2)}%
    \begin{scope}[x=\casePixel,y=-\casePixel,shift={(-#2,-#3)}]
      #6
    \end{scope}
  \end{tikzpicture}}
\definecolor{casegold}{HTML}{FFCE68}
\tikzset{
  case cue/.style={draw=casegold,line width=.8pt,preaction={draw=black!75,line width=1.55pt}},
  case border/.style={draw=white,line width=.8pt,dash pattern=on 3pt off 2pt,
    preaction={draw=black!75,line width=1.6pt,solid}},
  case tag/.style={font=\fontfamily{zi4}\upshape\bfseries\fontsize{8}{9}\selectfont,
    fill=white,text=black,inner xsep=2.5pt,inner ysep=1.5pt,rounded corners=.7pt}}

\hypersetup{pdftitle={FoveaFocus: Foveated Width-and-Depth Visual Test-Time Scaling for GUI Grounding}}
\makeatletter
\newcommand{\codeStatement}{\ifacl@anonymize Code is provided in the supplementary material.\else Code is available at \url{https://github.com/idd-d/FoveaFocus}.\fi}
\makeatother

\title{FoveaFocus: Foveated Width-and-Depth Visual Test-Time Scaling for GUI Grounding}
\author{Zihang Li\textsuperscript{1}\thanks{Equal contribution.} \quad Kean Shi\textsuperscript{2}\footnotemark[1]
  \quad Baobao Chang\textsuperscript{2}\thanks{Corresponding author
    (\href{mailto:chbb@pku.edu.cn}{\texttt{chbb@pku.edu.cn}}).}
  \\ \textsuperscript{1}School of Electronics Engineering and Computer Science, Peking University
  \\ \textsuperscript{2}State Key Laboratory of Multimedia Information Processing,
  \\ School of Computer Science, Peking University}

\begin{document}
\maketitle

\begin{abstract}
GUI grounding translates natural-language instructions into precise screen coordinates for visual GUI agents. On high-resolution professional interfaces, however, single-pass predictions suffer from region-level ambiguity and fine-grained click imprecision, whereas naive local crop-and-zoom often cuts off distant labels or headers needed to disambiguate candidates. We propose FoveaFocus, a training-free visual test-time scaling framework that unifies parallel width exploration and adaptive depth refinement via coordinate-driven foveated resampling. Using only predicted coordinates from a frozen model, FoveaFocus explores search width by clustering sampled full-screen clicks into candidate regions, bridges global and local views via a per-cluster density warp that magnifies nearby rows and columns while preserving full-screen context, and regulates refinement depth via local verification and a consistency gate. Across four frozen open-weight (7B--32B) and proprietary API backbones, FoveaFocus consistently improves grounding on ScreenSpot-Pro and OSWorld-G without fine-tuning. On ScreenSpot-Pro, it raises Qwen3-VL-32B-Instruct from 57.81\% to 76.79\% and non-reasoning GPT-6 Luna from 61.35\% to 72.55\%. \codeStatement
\end{abstract}

\section{Introduction}

Autonomous GUI agents rely on vision-language models to operate digital interfaces from screenshots, making GUI grounding from instructions to precise screen coordinates a critical link between planning and action \citep{cheng-etal-2024-seeclick,uground}. Despite recent progress in general and GUI-specialized models, single-pass grounding remains brittle on high-resolution professional desktops, where dense multi-panel workspaces compress tiny icons and visually repetitive controls into only a few pixels \citep{screenspotpro}.

\begin{figure*}[!t]
  \centering
\resizebox{\textwidth}{!}{%
\begin{tikzpicture}[
    x=1bp,y=1bp,inner sep=0pt,outer sep=0pt,
    font=\fontfamily{zi4}\upshape\fontsize{9}{10}\selectfont,
    panel title/.style={anchor=base west,font=\fontfamily{zi4}\upshape\bfseries\fontsize{10.5}{12}\selectfont},
    point label/.style={font=\fontfamily{zi4}\upshape\bfseries\fontsize{8.5}{10}\selectfont},
    slice label/.style={font=\fontfamily{zi4}\upshape\bfseries\fontsize{10}{11}\selectfont}]
  \definecolor{coverageBlue}{HTML}{2F5EB2}
  \definecolor{nearOrange}{HTML}{FF925F}
  \definecolor{farBlue}{HTML}{75B6F5}
  \definecolor{pieInk}{HTML}{25354A}
  \pgfplotsset{diagnostic axis/.style={
    width=174bp,height=79bp,scale only axis,anchor=south west,
    axis lines*=box,xtick pos=bottom,ytick pos=left,
    axis line style={draw=black!65,line width=.5bp},
    tick align=outside,major tick length=2.3bp,
    tick style={draw=black!65,line width=.5bp},
    tick label style={font=\fontfamily{zi4}\upshape\fontsize{8.4}{10}\selectfont,inner sep=2bp},
    xticklabel={\pgfmathprintnumber[assume math mode=true]{\tick}},
    yticklabel={\pgfmathprintnumber[assume math mode=true]{\tick}},
    xlabel style={font=\fontfamily{zi4}\upshape\fontsize{9}{10}\selectfont,at={(axis description cs:.5,-.18)},anchor=north},
    ylabel style={font=\fontfamily{zi4}\upshape\fontsize{9}{10}\selectfont,at={(axis description cs:-.13,.5)},anchor=south},
    scaled ticks=false,xmajorgrids,ymajorgrids,grid style={draw=black!16,line width=.35bp},
    enlargelimits=false,minor tick num=0,
  }}
  \path[use as bounding box] (0,0) rectangle (450,129);
  \node[panel title] at (0,120) {(a) Candidate coverage (T=1)};
  \node[panel title] at (231,120) {(b) First-click miss distance};

  \begin{axis}[diagnostic axis,at={(33bp,25bp)},
      xmin=0.4,xmax=16.6,ymin=55,ymax=66,
      xtick={1,4,8,12,16},ytick={56,58,60,62,64,66},
      xlabel={Number of full-screen draws, k},ylabel={Tasks with a hit (\%)}]
    \addplot[sharp plot,draw=none,mark=none,fill=coverageBlue,fill opacity=.10]
      coordinates {
        (1,56.93) (2,59.71) (3,61.10) (4,61.80)
        (5,62.43) (6,62.75) (7,62.87) (8,63.06)
        (9,63.25) (10,63.57) (11,63.69) (12,63.76)
        (13,64.14) (14,64.26) (15,64.33) (16,64.45)
      } \closedcycle;
    \addplot[sharp plot,draw=coverageBlue,line width=.9bp,line join=miter,
        mark=square*,mark size=1.4bp,mark options={solid,draw=coverageBlue,fill=coverageBlue,line width=.25bp}]
      coordinates {
        (1,56.93) (2,59.71) (3,61.10) (4,61.80)
        (5,62.43) (6,62.75) (7,62.87) (8,63.06)
        (9,63.25) (10,63.57) (11,63.69) (12,63.76)
        (13,64.14) (14,64.26) (15,64.33) (16,64.45)
      };
    \node[point label,text=coverageBlue,anchor=west,xshift=4bp,yshift=-1bp]
      at (axis cs:1,56.93) {56.93};
    \node[point label,text=coverageBlue,anchor=south,yshift=3.5bp]
      at (axis cs:8,63.06) {63.06};
    \node[point label,text=coverageBlue,anchor=south east,xshift=1bp,yshift=3bp]
      at (axis cs:16,64.45) {64.45};
  \end{axis}

  \begin{scope}[shift={(285,63)}]
    \def\nearMissCount{193}
    \def\validMissCount{679}
    \pgfmathtruncatemacro{\farMissCount}{\validMissCount-\nearMissCount}
    \pgfmathsetmacro{\nearFraction}{\nearMissCount/\validMissCount}
    \pgfmathsetmacro{\endAngle}{90-360*\nearFraction}
    \pgfmathsetmacro{\nearMidAngle}{(90+\endAngle)/2}
    \pgfmathsetmacro{\farMidAngle}{\nearMidAngle+180}
    \pgfmathsetmacro{\nearPercent}{100*\nearFraction}
    \pgfmathsetmacro{\farPercent}{100-\nearPercent}

    \begin{scope}[shift={(\farMidAngle:1.4bp)}]
      \path[fill=farBlue,draw=pieInk,line width=.7bp,line join=round]
        (0,0) -- (\endAngle:43bp) arc[start angle=\endAngle,end angle=-270,radius=43bp] -- cycle;
      \node[slice label] at (\farMidAngle:17bp)
        {\pgfmathprintnumber[fixed,precision=1,assume math mode=true]{\farPercent}\%};
      \coordinate (farEdge) at (-28:43bp);
    \end{scope}
    \begin{scope}[shift={(\nearMidAngle:2.7bp)}]
      \path[fill=nearOrange,draw=pieInk,line width=.7bp,line join=round]
        (0,0) -- (90:43bp) arc[start angle=90,end angle=\endAngle,radius=43bp] -- cycle;
      \node[slice label] at (\nearMidAngle:26bp)
        {\pgfmathprintnumber[fixed,precision=1,assume math mode=true]{\nearPercent}\%};
      \coordinate (nearEdge) at (36:43bp);
    \end{scope}
    \draw[pieInk!70,line width=.6bp] (nearEdge) -- (46,32) -- (57,32);
    \node[anchor=base west] at (62,35) {Within 20 units};
    \node[anchor=base west] at (62,23) {\nearMissCount\ misses};
    \draw[pieInk!70,line width=.6bp] (farEdge) -- (48,-25) -- (57,-25);
    \node[anchor=base west] at (62,-22) {Beyond 20 units};
    \node[anchor=base west] at (62,-34) {\farMissCount\ misses};
  \end{scope}
\end{tikzpicture}%
}
  \caption{\textbf{Diagnostic analysis of full-screen predictions on ScreenSpot-Pro.} Evaluated with Qwen3-VL-8B-Instruct under stochastic sampling at temperature $T=1$: (a) Pass@$k$ coverage rises steadily with additional draws, motivating parallel width exploration; (b) 28.4\% of valid first-click misses fall within 20 normalized units ($[0,1000]^2$) of the target box, motivating local depth refinement.}
  \label{fig:intro-diagnostics}
\end{figure*}
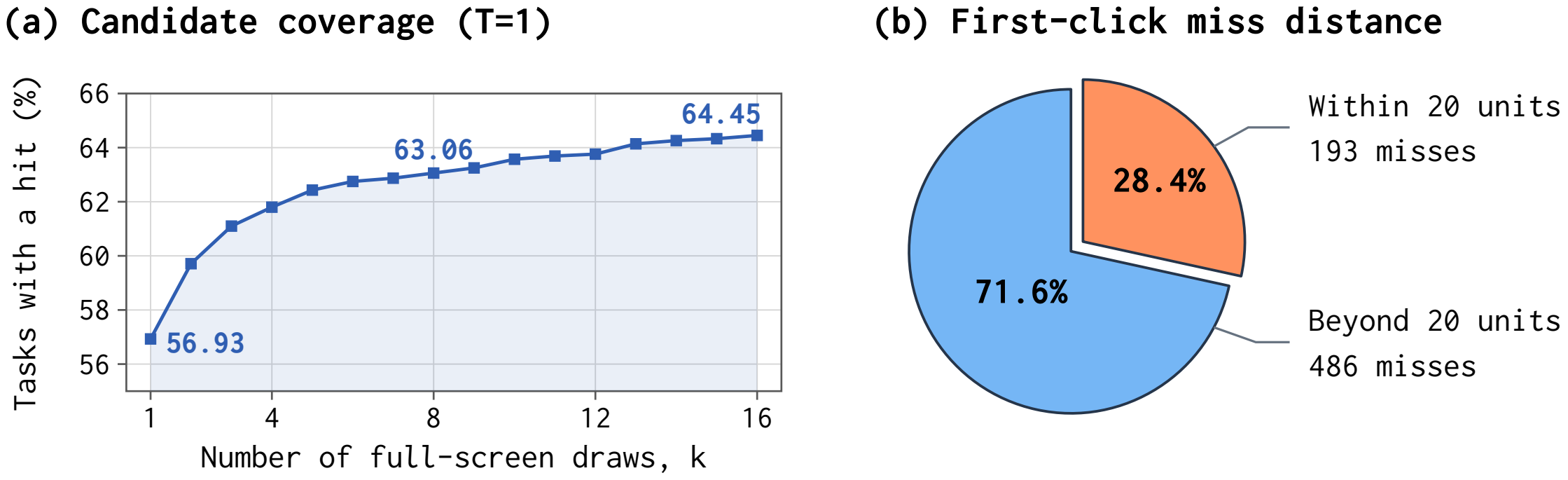

Inspecting full-screen predictions reveals two distinct failure modes \citep{bami,scalediag}: missing the target region, or locating the right control yet clicking just outside its box. With independent stochastic draws from Qwen3-VL-8B-Instruct at temperature $T=1$ on ScreenSpot-Pro, Pass@$k$ (at least one hit in $k$ draws) rises from 56.93\% ($k=1$) to 63.06\% ($k=8$) and 64.45\% ($k=16$) (Figure~\ref{fig:intro-diagnostics}a), while 28.4\% of valid first-click misses lie within 20 normalized units of the target (Figure~\ref{fig:intro-diagnostics}b). In language modeling, test-time scaling operates along two axes \citep{snell-test-time}: parallel sampling (\emph{width}), such as self-consistency \citep{wang-self-consistency} and best-of-$N$, and sequential revision (\emph{depth}). Mapped to GUI grounding, these axes directly address the two failures above, using width to explore candidate regions and depth to correct fine offsets. Yet existing methods rarely realize both: some decode greedily on cropped views \citep{regionfocus,mvp} whose local crops omit distant cues, while others zoom along a single unrecoverable path or require internal attention or token probabilities.

\begin{figure}[!b]
  \centering
  \includegraphics[width=\linewidth]{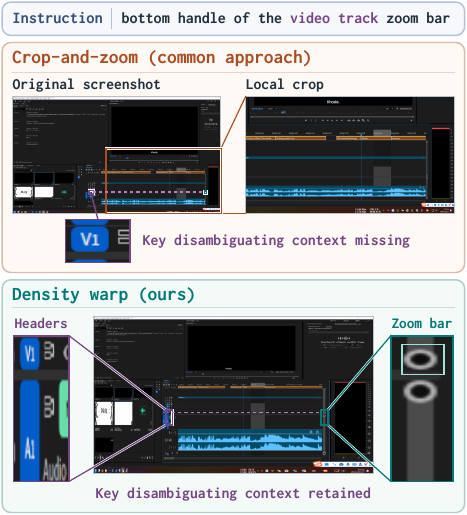}
  \caption{\textbf{Finding the video-track zoom handle in Premiere Pro.} Local crop-and-zoom cuts off the left-edge track headers needed to identify which right-edge handle belongs to the video track, whereas our density warp magnifies the target handle while retaining this key disambiguating context.}
  \label{fig:context}
\end{figure}

These findings motivate macro full-screen exploration followed by micro local refinement, yet jumping directly to local crops hits a context--precision trade-off. In Figure~\ref{fig:context}, finding the bottom handle of the video-track zoom bar requires matching identical right-edge handles to left-edge headers such as V1 and A1, which a local crop cuts off. Unlike attention-guided image warping \citep{attwarp}, GUI grounding yields explicitly spatial outputs, so the model's own predicted coordinates can guide non-uniform resampling without accessing internal attention, magnifying candidates while retaining global context.

We introduce \textbf{FoveaFocus}, a training-free foveated test-time scaling framework driven solely by predicted coordinates, without accessing internal attention or token probabilities. FoveaFocus performs macro \emph{width search} by sampling and clustering full-screen clicks, applies a per-cluster \emph{foveated warp} to expand nearby rows and columns while preserving distant cues, and conducts micro \emph{adaptive refinement} via local verification and a coordinate-only consistency gate that returns confident clicks early or triggers deeper zoom-in and selection.

Our main contributions are threefold:
\begin{itemize}\setlength{\itemsep}{1pt}\setlength{\parskip}{0pt}\setlength{\topsep}{2pt}
  \item We unify parallel width exploration and adaptive depth refinement for high-resolution GUI grounding in \textbf{FoveaFocus}, addressing coverage and near-miss failures without context-losing crops, unrecoverable single-path zoom, or internal-state access.
  \item We bridge full-screen width exploration and local zoom-in with a coordinate-driven foveated warp that preserves global disambiguating context, paired with a coordinate-only consistency gate for selective refinement.
  \item On four open-weight and proprietary API backbones, FoveaFocus consistently improves single-pass accuracy, reaching 76.79\% on ScreenSpot-Pro and 87.65\% on OSWorld-G.
\end{itemize}

\begin{figure*}[!t]
  \centering
  \input{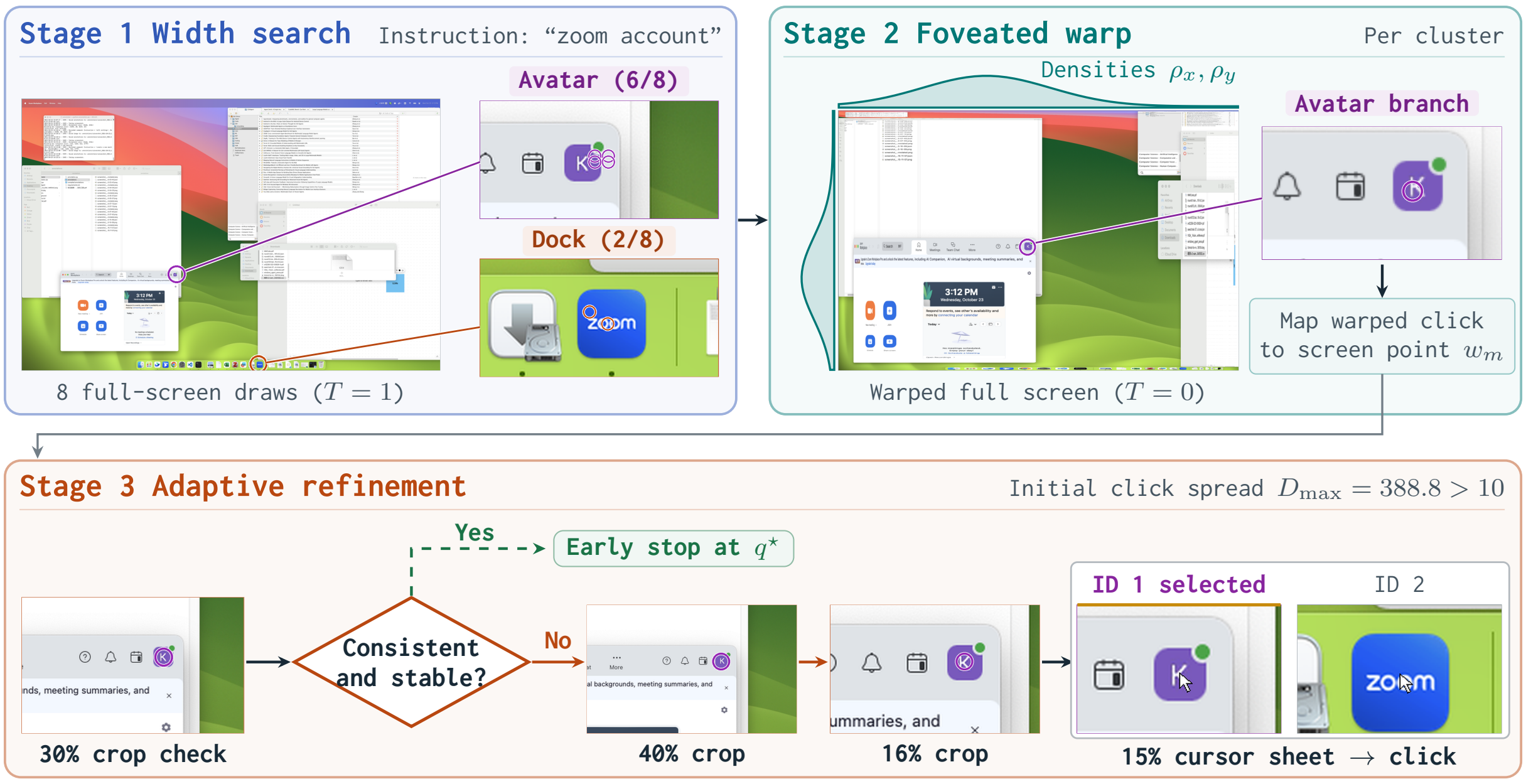}
  \caption{\textbf{Overview of FoveaFocus.} Illustrated on a ScreenSpot-Pro Zoom task: \textbf{Stage~1} samples and clusters full-screen clicks to explore candidate regions; \textbf{Stage~2} constructs a per-cluster foveated warp from 1D densities $\rho_x,\rho_y$ to magnify each candidate while retaining global context; \textbf{Stage~3} runs a 30\% local verification crop and applies a coordinate-only consistency gate, either returning confident clicks early or triggering progressive zoom-in and cursor-sheet selection.}
  \label{fig:overview}
\end{figure*}

\section{Related Work}

\paragraph{GUI grounding models.}
Specialized GUI grounding models adapt vision-language backbones via interface pretraining, layout synthesis, and reinforcement learning \citep{cheng-etal-2024-seeclick,uground,osworldg,uitars15,maiui,gta1,uivenus15,bigrounder}, while general-purpose and API models also output screen coordinates \citep{qwen3vl-report,gpt6luna}. Under fixed visual-token caps, single-pass models still struggle on high-resolution desktops with tiny icons and dense toolbars \citep{screenspotpro,scalediag}. FoveaFocus is orthogonal to post-training and applies directly to frozen general-purpose or GUI-specialized backbones.

\paragraph{Test-time scaling in GUI grounding.}
In language modeling, test-time scaling allocates compute along parallel sampling (e.g., self-consistency \citep{wang-self-consistency} and best-of-$N$) and sequential revision \citep{snell-test-time}. Training-free GUI methods adapt these axes via multi-view aggregation and iterative zooming: multi-view pipelines induce diversity via preset or attention-guided crops \citep{regionfocus,mvp} whose individual local views omit distant cues, single-path zoom-in narrows windows sequentially \citep{screenspotpro,wu-etal-2025-dimo} at the risk of unrecoverable initial errors, and tree-search methods explore multiple region branches \citep{drsgui}. To regulate depth or verify and select candidates, prior work relies on token probabilities, internal attention, or auxiliary models \citep{autofocus,uizoomer,mhvf,adaground,groundcascade,bami}, or tracks cross-zoom displacement from a starting point selected by global--local agreement \citep{zoomclick}. FoveaFocus instead links full-screen sampling and local zoom via single-image warps and gates depth on one frozen model without accessing internal attention or token probabilities.

\paragraph{Foveated spatial resampling.}
Non-uniform spatial resampling allocates resolution toward salient regions via learned saliency layers \citep{zoom}, foveated magnification around detection priors \citep{thavamani2021fovea,thavamani2023lzu}, or axis-wise attention maps in AttWarp \citep{attwarp}. Exploiting the explicitly spatial outputs of GUI grounding, FoveaFocus constructs separable density maps directly from predicted coordinates without accessing internal attention.

\begin{samepage}
\section{Method}
\label{sec:method}
Given a screenshot $I \in \mathbb{R}^{H \times W \times 3}$, a natural-language instruction $s$, and a frozen vision-language model $\mathcal{M}$, GUI grounding predicts a pixel coordinate $\hat p=(\hat x,\hat y)$ inside the target element.\par
\end{samepage}

FoveaFocus operates purely in input--output space without modifying model weights or accessing internal states such as attention maps or token logits: it queries $\mathcal{M}$ on resampled or cropped views paired with $s$ and parses returned coordinates or candidate identifiers. As illustrated in Figure~\ref{fig:overview}, inference proceeds through three coordinated stages: macro \emph{width search} over full-screen proposals (Stage~1), focus+context \emph{foveated warping} around each candidate cluster (Stage~2), and consistency-gated \emph{adaptive refinement} (Stage~3). Full algorithmic steps, boundary handling, and fallback rules appear in Algorithm~\ref{alg:foveafocus} and Appendix~\ref{app:implementation}.

\subsection{Stage 1: Width search}
\label{sec:proposals}

Single-pass full-screen predictions on dense interfaces often miss tiny icons or latch onto visually similar distractors, whereas parallel stochastic sampling substantially broadens candidate coverage (Figure~\ref{fig:intro-diagnostics}a). To surface diverse yet compact candidate regions, we query $\mathcal{M}$ independently $N$ times on $I$ at sampling temperature $T>0$. To compare predictions invariantly across screen resolutions, each pixel coordinate $p=(x,y)$ is projected onto a normalized $[0,1000]^2$ plane as $\bar p=(1000x/W,1000y/H)$. Grouping the valid sampled point set $P$ via complete-linkage hierarchical clustering \citep{mullner-linkage} in $\bar p$ space at Euclidean distance threshold $\tau_c$ yields $M$ candidate clusters ranked by descending size, each represented by its mean pixel coordinate $c_m=(c_{m,x},c_{m,y})$.

\subsection{Stage 2: Foveated warp}

Cropping tightly around $c_m$ enlarges nearby controls at the cost of severing distant labels, headers, and row or column alignments. Instead, we bridge global exploration and local inspection by constructing a per-cluster focus+context view via separable non-uniform spatial resampling. Given cluster $m$'s normalized focus $(\xi_x,\xi_y)=(c_{m,x}/W,c_{m,y}/H)\in[0,1)^2$ (omitting the subscript $m$ on $\xi_a,\rho_a,F_a$ for brevity), we define a 1D Gaussian-boosted sampling density and its normalized cumulative map along each axis $a\in\{x,y\}$:
\begin{align}
 \rho_a(t) &= 1+\alpha
  \exp\!\left(-\frac{(t-\xi_a)^2}{2\sigma^2}\right), \label{eq:rho}\\
 F_a(t) &= \frac{\int_0^t \rho_a(z)\,dz}
                 {\int_0^1 \rho_a(z)\,dz}, \label{eq:cdf}
\end{align}
where $\alpha>0$ controls peak magnification strength and $\sigma>0$ sets the focal bandwidth. An original normalized coordinate $t\in[0,1]$ maps to $F_a(t)$ in the warped view. Because $\rho_a(t)>0$ everywhere, $F_a$ is strictly increasing with $F_a(0)=0$ and $F_a(1)=1$, preserving the full-screen field of view and global spatial ordering. Crucially, the derivative $F'_a(t)\propto \rho_a(t)$ governs local scale: intervals near $\xi_a$ where $F'_a(t)>1$ expand in the output, whereas peripheral intervals where $F'_a(t)<1$ are smoothly compressed rather than discarded.

To render cluster $m$'s warped view $\widetilde I_m$ at normalized coordinates $(u,v)\in[0,1]^2$, we apply bilinear inverse mapping $I_{\mathrm{bilin}}$ on $I$:
\begin{equation}
 \widetilde I_m(u,v)=
 I_{\mathrm{bilin}}\!\left(F_x^{-1}(u),F_y^{-1}(v)\right).
 \label{eq:resample}
\end{equation}
Constructing an independent single-focus warp per cluster strongly magnifies the horizontal and vertical bands passing through $c_m$ without multi-focus distortion between distant candidates, while keeping peripheral cues visible in place. Querying $\mathcal{M}$ greedily on $\widetilde I_m$ yields a normalized click $(\hat u_m,\hat v_m)\in[0,1]^2$, mapped back to original pixels via $F_a^{-1}$:
\begin{equation}
 w_m=\left(W F_x^{-1}(\hat u_m),\;H F_y^{-1}(\hat v_m)\right).
 \label{eq:point}
\end{equation}

\subsection{Stage 3: Adaptive refinement}
\label{sec:refine}

While $\widetilde I_m$ resolves region-level ambiguity using global context, pixel-accurate placement on tiny controls benefits from undistorted local inspection. At the same time, running deep multi-step zoom-in on every task is wasteful when predictions already agree globally and remain stable locally. Stage~3 therefore couples an undistorted local verification pass with a coordinate-only consistency gate.

\paragraph{Local verification.}
Around each warped prediction $w_m$, we extract an aspect-preserving crop spanning fraction $r_0\in(0,1)$ of the screen width and height, upsample it, and query $\mathcal{M}$ greedily to obtain a locally verified pixel coordinate $q_m$.

\begin{table*}[!t]
  \centering
  \footnotesize
  \setlength{\tabcolsep}{2.2pt}
  \renewcommand{\arraystretch}{0.95}
  \begin{tabular*}{\textwidth}{@{\extracolsep{\fill}}l*{15}{r}@{}}
    \toprule
    & \multicolumn{2}{c}{Development} & \multicolumn{2}{c}{Creative}
    & \multicolumn{2}{c}{CAD} & \multicolumn{2}{c}{Scientific}
    & \multicolumn{2}{c}{Office} & \multicolumn{2}{c}{OS}
    & \multicolumn{3}{c}{Overall}\\
    \cmidrule(lr){2-3}\cmidrule(lr){4-5}\cmidrule(lr){6-7}\cmidrule(lr){8-9}
    \cmidrule(lr){10-11}\cmidrule(lr){12-13}\cmidrule(l){14-16}
    Model/method & Text & Icon & Text & Icon & Text & Icon & Text & Icon & Text & Icon & Text & Icon & Text & Icon & All\\
    Tasks & 154 & 145 & 198 & 143 & 197 & 64 & 144 & 110 & 177 & 53 & 107 & 89 & 977 & 604 & 1,581\\
    \midrule
    \multicolumn{16}{@{}l}{\textbf{Published 7--8B systems} \citep{sspro-leaderboard}}\\
    UGround-V1-7B & 51.9 & 2.8 & 47.5 & 9.8 & 18.8 & 1.6 & 57.6 & 14.5 & 60.5 & 13.2 & 38.3 & 7.9 & 45.2 & 8.1 & 31.06\\
    GTA1-7B & 73.4 & 30.3 & 67.2 & 26.6 & 57.9 & 23.4 & 70.8 & 35.5 & 83.6 & 62.3 & 56.1 & 42.7 & 68.6 & 34.3 & 55.47\\
    BAMI-7B & 81.8 & 26.9 & 68.2 & 23.8 & 58.4 & 29.7 & 77.8 & 36.4 & 83.6 & 60.4 & 71.0 & 41.6 & 72.9 & 33.3 & 57.75\\
    MAI-UI-8B & 85.1 & 51.0 & 76.3 & 29.4 & 73.1 & 42.2 & 77.1 & 36.4 & 89.3 & 56.6 & 80.4 & 49.4 & 79.9 & 42.5 & 65.65\\
    Indeed-UI-8B & 86.4 & 69.7 & 82.8 & 48.3 & 74.6 & 51.6 & 86.8 & 52.7 & 93.8 & 64.2 & 76.6 & 53.9 & 83.6 & 56.8 & 73.37\\
    \midrule
    \multicolumn{16}{@{}l}{\textbf{Published 30--35B systems} \citep{sspro-leaderboard}}\\
    GTA1-32B & 83.1 & 37.9 & 72.2 & 25.9 & 70.1 & 31.2 & 84.7 & 39.1 & 89.3 & 64.2 & 76.6 & 51.7 & 78.9 & 38.9 & 63.63\\
    MAI-UI-32B & 86.4 & 40.7 & 82.8 & 37.8 & 70.1 & 45.3 & 91.7 & 46.4 & 90.4 & 71.7 & 78.5 & 34.8 & 83.0 & 43.4 & 67.87\\
    UI-Venus-1.5-30B-A3B & 87.7 & 57.9 & 75.8 & 41.3 & 70.6 & 40.6 & 84.0 & 47.3 & 89.8 & 69.8 & 83.2 & 56.2 & 81.2 & 51.0 & 69.64\\
    duvo-eye-1 (35B-A3B) & 84.4 & 67.6 & 79.3 & 49.0 & 71.6 & 45.3 & 82.6 & 54.5 & 89.3 & 81.1 & 84.1 & 65.2 & 81.4 & 59.3 & 72.93\\
    Indeed-UI-32B & 90.3 & 66.2 & 81.3 & 46.9 & 78.2 & 51.6 & 91.0 & 50.9 & 92.7 & 66.0 & 78.5 & 43.8 & 85.3 & 54.0 & 73.31\\
    \midrule
    \textbf{UI-TARS-1.5-7B} & 51.9 & 4.8 & 47.0 & 10.5 & 35.5 & 10.9 & 52.8 & 20.9 & 71.8 & 22.6 & 42.1 & 13.5 & 50.3 & 12.6 & 35.86\\
    \enspace $+$~RegionFocus & 60.4 & 14.5 & 59.1 & 15.4 & 37.6 & 17.2 & 72.9 & 25.5 & 76.3 & 43.4 & 49.5 & 25.8 & 59.1 & 21.2 & 44.59\\
    \enspace $+$~MVP & 74.0 & \textbf{28.3} & \textbf{66.7} & \textbf{27.3} & 64.0 & 21.9 & 78.5 & 30.9 & 81.4 & 45.3 & 68.2 & \textbf{38.2} & 71.9 & 30.8 & 56.17\\
    \enspace $+$~FoveaFocus(Ours) & \textbf{74.7} & 25.5 & 66.2 & 25.9 & \textbf{69.0} & \textbf{29.7} & \textbf{80.6} & \textbf{32.7} & \textbf{84.2} & \textbf{54.7} & \textbf{70.1} & 36.0 & \textbf{73.9} & \textbf{31.5} & \textbf{57.69}\\
    \midrule
    \textbf{Qwen3-VL-8B-Instruct} & 82.5 & 31.7 & 69.2 & 20.3 & 62.4 & 20.3 & 78.5 & 29.1 & 84.2 & 35.8 & 74.8 & 36.0 & 74.6 & 28.3 & 56.93\\
    \enspace $+$~RegionFocus & 84.4 & 37.9 & 78.8 & 30.8 & 77.7 & 32.8 & 86.1 & 40.0 & 87.6 & 47.2 & 78.5 & 39.3 & 82.1 & 37.1 & 64.90\\
    \enspace $+$~MVP & 88.3 & 37.2 & 79.3 & 31.5 & 73.1 & \textbf{35.9} & 84.0 & 36.4 & 89.3 & 60.4 & 80.4 & 47.2 & 82.1 & 39.1 & 65.65\\
    \enspace $+$~FoveaFocus(Ours) & \textbf{89.6} & \textbf{52.4} & \textbf{84.8} & \textbf{41.3} & \textbf{82.2} & \textbf{35.9} & \textbf{91.0} & \textbf{46.4} & \textbf{91.0} & \textbf{77.4} & \textbf{83.2} & \textbf{49.4} & \textbf{86.9} & \textbf{48.7} & \textbf{72.30}\\
    \midrule
    \textbf{Qwen3-VL-32B-Instruct} & 76.6 & 22.1 & 77.3 & 28.0 & 62.4 & 31.2 & 83.3 & 36.4 & 86.4 & 50.9 & 62.6 & 23.6 & 75.1 & 29.8 & 57.81\\
    \enspace $+$~RegionFocus & 79.9 & 28.3 & 82.8 & 34.3 & 72.6 & 42.2 & 86.1 & 40.9 & 90.4 & 60.4 & 68.2 & 25.8 & 80.6 & 35.9 & 63.50\\
    \enspace $+$~MVP & 90.3 & 50.3 & 86.4 & 47.6 & 83.2 & 48.4 & 90.3 & 44.5 & 91.5 & \textbf{75.5} & \textbf{86.9} & \textbf{59.6} & 87.9 & 52.0 & 74.19\\
    \enspace $+$~FoveaFocus(Ours) & \textbf{92.9} & \textbf{54.5} & \textbf{87.9} & \textbf{51.0} & \textbf{86.8} & \textbf{51.6} & \textbf{91.0} & \textbf{50.0} & \textbf{96.0} & \textbf{75.5} & \textbf{86.9} & 58.4 & \textbf{90.3} & \textbf{55.0} & \textbf{76.79}\\
    \midrule
    \textbf{GPT-6 Luna} {\scriptsize(\texttt{effort=none})} & 79.9 & 37.9 & 77.8 & 43.4 & 54.8 & 21.9 & 82.6 & 37.3 & 88.7 & 47.2 & 72.0 & 39.3 & 75.5 & 38.4 & 61.35\\
    \enspace $+$~RegionFocus & 80.5 & 46.2 & 81.8 & 56.6 & 53.3 & \textbf{37.5} & 84.7 & 42.7 & 88.7 & 62.3 & 73.8 & 49.4 & 76.7 & 49.0 & 66.10\\
    \enspace $+$~MVP$^\dagger$ & --- & --- & --- & --- & --- & --- & --- & --- & --- & --- & --- & --- & --- & --- & ---\\
    \enspace $+$~FoveaFocus(Ours) & \textbf{91.6} & \textbf{57.2} & \textbf{85.4} & \textbf{60.1} & \textbf{70.1} & \textbf{37.5} & \textbf{86.1} & \textbf{46.4} & \textbf{89.8} & \textbf{71.7} & \textbf{76.6} & \textbf{58.4} & \textbf{83.2} & \textbf{55.3} & \textbf{72.55}\\
    \bottomrule
  \end{tabular*}
  \caption{Click accuracy (\%) on ScreenSpot-Pro (1,581 tasks). Backbone rows use single-pass grounding ($T=1.0$ on open-weight models); indented rows add training-free scaling. Leaderboard systems: \href{https://huggingface.co/osunlp/UGround-V1-7B}{UGround-V1} \citep{uground}, GTA1 \citep{gta1}, BAMI \citep[with GPT-5 correction]{bami}, MAI-UI \citep{maiui}, UI-Venus-1.5 \citep{uivenus15}, duvo-eye-1 \citep{duvoeye}, and Indeed-UI \citep{indeedui}. Bold marks the best per backbone. $^\dagger$Unavailable via black-box API (needs internal attention).}
  \label{tab:sspro-comparison}
\end{table*}

\paragraph{Consistency-gated early stopping.}
Unambiguous tasks exhibit both tight consensus among initial full-screen samples and minimal shift between the warped view and undistorted local verification. Let $m^\star$ denote the top-ranked valid cluster, with warped prediction $w^\star=w_{m^\star}$, local prediction $q^\star=q_{m^\star}$, and $r_0$ crop dimensions $(w_c,h_c)$ in original pixels. We compute global initial spread and normalized local displacement as
\begin{align}
 D_{\max} &= \max_{p_i,p_j\in P}\|\bar p_i-\bar p_j\|_2, \label{eq:dmax}\\
 D_{\mathrm{local}} &=
 \sqrt{\left(\frac{q^\star_x-w^\star_x}{w_c}\right)^2+
       \left(\frac{q^\star_y-w^\star_y}{h_c}\right)^2}. \label{eq:drf}
\end{align}
Here $D_{\max}$ measures whether all full-screen proposals agree on a single neighborhood, while $D_{\mathrm{local}}$ measures whether $q^\star$ stays anchored to $w^\star$ under undistorted zoom. When $D_{\max}\leq\tau_{\max}$ and $D_{\mathrm{local}}\leq\tau_{\mathrm{local}}$, inference stops early and returns $\hat p = q^\star$.

\paragraph{Progressive refinement and selection.}
When either gate condition is violated---indicating competing candidate regions or local drift---each candidate branch undergoes two progressive greedy crop-and-zoom rounds on $I$ at decreasing window ratios $r_1 > r_2$, each recentered on the branch's latest prediction. Following Set-of-Mark prompting \citep{som}, we then tile the refined candidates into a contact sheet of $r_s$-scale crops, marking each candidate point with a labeled cursor tip, and query $\mathcal{M}$ greedily to select the final coordinate $\hat p$.

\section{Experimental Setup}

\paragraph{Benchmarks and metric.}
We evaluate on two high-resolution GUI grounding benchmarks: ScreenSpot-Pro (1,581 English tasks---977 text and 604 icon targets---across six domains, 23 desktop applications, and three operating systems) \citep{screenspotpro}, and the 510 clickable tasks (470 rectangles, 40 polygons; excluding 54 refusal tasks) from OSWorld-G's \href{https://github.com/xlang-ai/OSWorld-G/blob/daa6bd8e0e629f0917ad2984df930bf0bd967540/benchmark/OSWorld-G_refined.json}{refined annotations} across four capability dimensions \citep{osworldg}. Given only the screenshot and instruction, each method outputs one pixel coordinate, scored inside the target region (including rectangle boundaries and ray-crossing polygon containment); invalid outputs count as misses, and tasks are weighted equally.

\begin{table*}[!t]
  \centering
  \small
  \setlength{\tabcolsep}{4pt}
  \renewcommand{\arraystretch}{0.93}
  \begin{tabular*}{\textwidth}{@{\extracolsep{\fill}}lrrrrr@{}}
    \toprule
    \textbf{Model/method} &
      {\bfseries\shortstack[r]{Text\\matching}} &
      {\bfseries\shortstack[r]{Element\\recognition}} &
      {\bfseries\shortstack[r]{Layout\\understanding}} &
      {\bfseries\shortstack[r]{Fine-grained\\manipulation}} &
      \textbf{Overall}\\
    Clickable targets & 240 & 306 & 239 & 132 & 510\\
    \midrule
    \multicolumn{6}{@{}l}{\textbf{Published models}}\\
    BiGrounder-4B        & 84.17 & 82.68 & 81.59 & 63.64 & 76.86\\
    AA-VL-4B             & 85.83 & 81.70 & 83.26 & 65.15 & 77.65\\
    MAI-UI-8B            & 86.67 & 82.35 & 84.10 & 64.39 & 78.24\\
    duvo-eye-1 (35B-A3B) & 88.75 & 86.60 & 87.45 & 75.76 & 82.94\\
    \midrule
    \textbf{UI-TARS-1.5-7B} & 80.00 & 68.95 & 71.13 & 57.58 & 67.65\\
    \enspace $+$~RegionFocus & 79.58 & 73.86 & 74.90 & \textbf{59.09} & 70.78\\
    \enspace $+$~MVP         & 81.25 & 77.45 & 79.08 & 57.58 & 72.75\\
    \enspace $+$~FoveaFocus(Ours) & \textbf{81.67} & \textbf{81.37} & \textbf{84.52} & \textbf{59.09} & \textbf{76.67}\\
    \midrule
    \textbf{Qwen3-VL-8B-Instruct} & 85.83 & 76.80 & 79.50 & 65.15 & 74.51\\
    \enspace $+$~RegionFocus & 86.25 & 83.33 & \textbf{86.61} & \textbf{69.70} & 80.00\\
    \enspace $+$~MVP         & \textbf{87.50} & 77.78 & 78.24 & 66.67 & 75.29\\
    \enspace $+$~FoveaFocus(Ours) & 86.67 & \textbf{87.25} & 86.19 & 65.91 & \textbf{81.37}\\
    \midrule
    \textbf{Qwen3-VL-32B-Instruct} & 87.50 & 83.66 & 84.10 & 67.42 & 79.61\\
    \enspace $+$~RegionFocus & 86.67 & 88.89 & \textbf{91.21} & 62.88 & 81.96\\
    \enspace $+$~MVP         & \textbf{88.33} & 82.68 & 82.85 & \textbf{69.70} & 79.80\\
    \enspace $+$~FoveaFocus(Ours) & 87.08 & \textbf{91.18} & 87.45 & 68.18 & \textbf{84.51}\\
    \midrule
    \textbf{GPT-6 Luna} {\scriptsize(\texttt{effort=none})} & \textbf{89.17} & 90.52 & 89.96 & 74.24 & 85.49\\
    \enspace $+$~RegionFocus & 88.33 & \textbf{93.14} & \textbf{92.05} & 71.21 & 86.08\\
    \enspace $+$~MVP$^\dagger$ & --- & --- & --- & --- & ---\\
    \enspace $+$~FoveaFocus(Ours) & 87.08 & 92.48 & \textbf{92.05} & \textbf{78.03} & \textbf{87.65}\\
    \bottomrule
  \end{tabular*}
  \caption{Click accuracy (\%) on the 510 clickable OSWorld-G tasks with refined instructions (tasks may span multiple capabilities). Published models are scored on the same subset from released predictions \citep{aavl,maiui,duvoeye} or category rates \citep{bigrounder} (Appendix~\ref{app:implementation}). Bold marks the best score per backbone. $^\dagger$Unavailable via black-box API.}
  \label{tab:osworld-comparison}
\end{table*}

\paragraph{Backbones and baselines.}
We evaluate four frozen backbones spanning GUI-specialized, general-purpose open-weight, and proprietary API models: \href{https://huggingface.co/ByteDance-Seed/UI-TARS-1.5-7B}{UI-TARS-1.5-7B} \citep{uitars15}, \href{https://huggingface.co/Qwen/Qwen3-VL-8B-Instruct}{Qwen3-VL-8B-Instruct}, \href{https://huggingface.co/Qwen/Qwen3-VL-32B-Instruct}{Qwen3-VL-32B-Instruct} \citep{qwen3vl-report}, and GPT-6 Luna (\texttt{gpt-6-luna} with reasoning effort \texttt{none}; \citealp{gpt6luna}). On each backbone, we compare single-pass grounding ($T=1.0$ on open-weight models) against RegionFocus \citep{regionfocus}, MVP \citep{mvp}, and FoveaFocus under each method's protocol; because MVP requires internal cross-attention maps to propose views, it is inapplicable to black-box APIs such as GPT-6 Luna. Tables~\ref{tab:sspro-comparison} and~\ref{tab:osworld-comparison} also report published 4B--35B GUI grounding systems from official leaderboards and prediction releases for reference (Appendix~\ref{app:implementation}).

\paragraph{Implementation details.}
Unless varied in ablations, FoveaFocus uses $N=8$ stochastic draws ($T=1.0$) with $\tau_c=10$ in Stage~1, greedy decoding ($T=0$) thereafter, warp parameters $(\alpha,\sigma)=(24,0.16)$ in Stage~2, and $r_0=0.30$, $(\tau_{\max},\tau_{\mathrm{local}})=(10,0.05)$, $(r_1,r_2)=(0.40,0.16)$, and $r_s=0.15$ in Stage~3. Normalized $[0,1000)^2$ outputs are divided by $1{,}000$. Each cluster issues one warp query and each distinct valid $r_0$ crop once; post-gate refinement ($r_1, r_2$) and selection share a cap of 16 attempts and $64{,}000$ visual tokens per task (Appendices~\ref{app:implementation}--\ref{app:prompts}). All open-weight experiments run on eight NVIDIA A40 GPUs (48 GB each) with vLLM.

\section{Results and Analysis}
\label{sec:results}

\subsection{Main Result}

\paragraph{ScreenSpot-Pro.}
Across all four backbones in Table~\ref{tab:sspro-comparison}, FoveaFocus boosts single-pass accuracy by 11.20--21.83 points, reaching 57.69\% on UI-TARS-1.5-7B, 72.30\% on Qwen3-VL-8B, 76.79\% on Qwen3-VL-32B, and 72.55\% on GPT-6 Luna. Scaling Qwen $4\times$ (8B to 32B) adds just 0.88 points single-pass (56.93\%--57.81\%) as tiny icons remain below 30\%; FoveaFocus nearly doubles Qwen-32B icons to 55.0\% and lifts GPT-6 Luna icons from 38.4\% to 55.3\%, leading or tying all 15 columns on Qwen-8B and GPT-6 Luna. It beats RegionFocus by 6.45--13.29 points on all backbones and white-box MVP by 1.52--6.65 on open-weight models while supporting black-box APIs. Without GUI fine-tuning, Qwen-8B and GPT-6 Luna with FoveaFocus surpass 30--32B specialists such as GTA1-32B (63.63\%), MAI-UI-32B (67.87\%), and UI-Venus-1.5 (69.64\%), while Qwen-32B with FoveaFocus achieves the highest accuracy among the systems listed in Table~\ref{tab:sspro-comparison}, including Indeed-UI-32B (73.31\%) and Indeed-UI-8B (73.37\%).

\begin{figure*}[!t]
  \centering
  \input{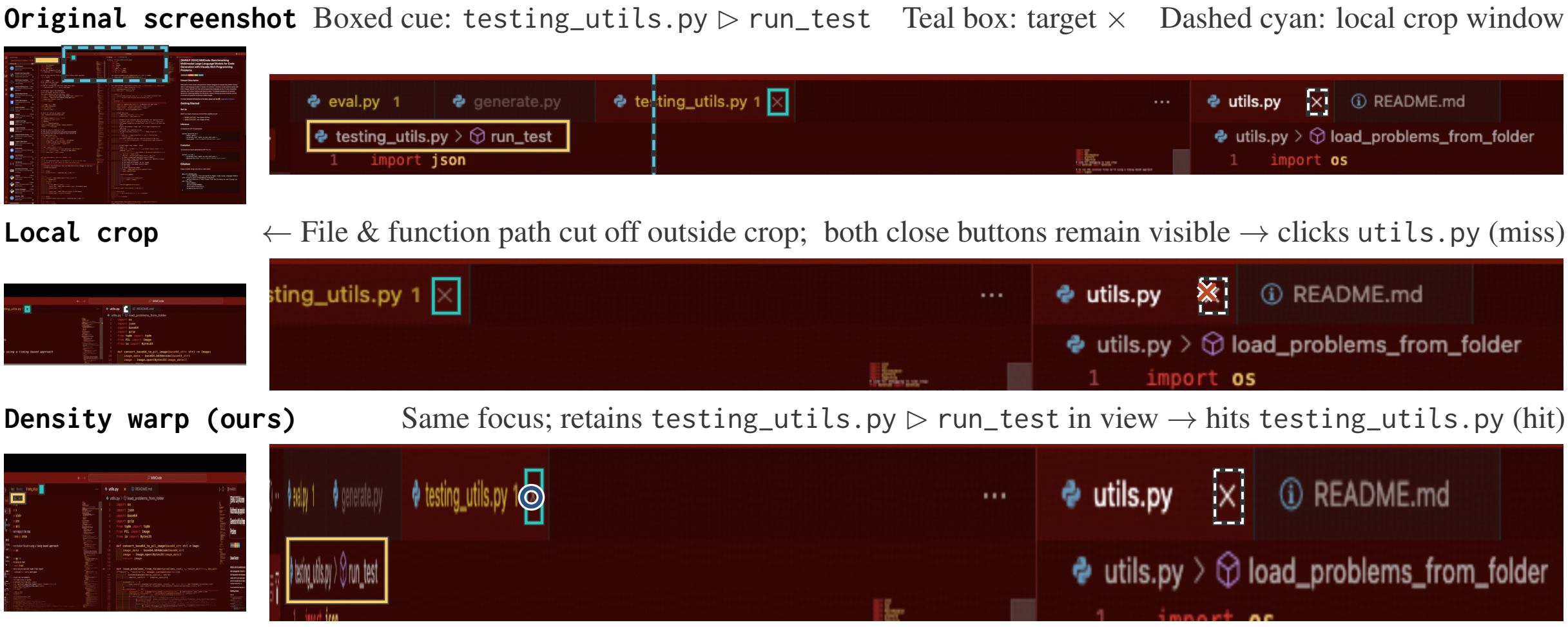}
  \caption{\textbf{Disambiguating visible tab-close buttons via preserved context in VS Code.} For ``Close the utils file with the \texttt{run\_test} function,'' both close buttons remain inside the local crop, yet the crop boundary (dashed cyan) cuts off the breadcrumb (\texttt{testing\_utils.py} $\rhd$ \texttt{run\_test}), leading Qwen to click \texttt{utils.py} (cross); at the same focus, our warp retains it and hits \texttt{testing\_utils.py} (circle).}
  \label{fig:case-analysis}
\end{figure*}

\begin{figure*}[!t]
  \centering
  \input{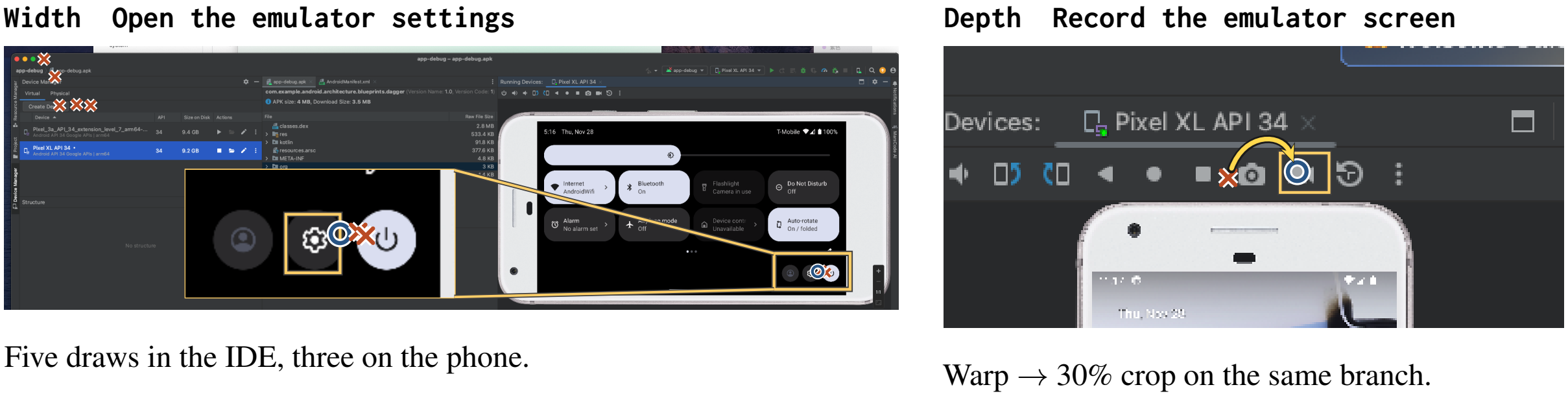}
  \caption{\textbf{Complementary roles of width search and depth refinement in Android Studio.} \textbf{Left:} Five full-screen draws land on IDE distractors (crosses), whereas parallel sampling reaches the phone settings gear (circle). \textbf{Right:} Undistorted 30\% local refinement shifts a near-miss warped click (cross) onto the recording button (circle).}
  \label{fig:search-refinement}
\end{figure*}

\paragraph{OSWorld-G.}
On the 510 clickable targets (Table~\ref{tab:osworld-comparison}), FoveaFocus achieves the best overall accuracy on every backbone, gaining 2.16--9.02 points over single-pass grounding to reach 76.67\% on UI-TARS-1.5-7B, 81.37\% on Qwen3-VL-8B, 84.51\% on Qwen3-VL-32B, and 87.65\% on GPT-6 Luna. Open-weight gains peak on element recognition and layout understanding (up to +12.42 and +13.39 points). On stronger backbones, MVP adds only +0.19 on Qwen-32B overall, and RegionFocus hurts fine-grained manipulation on Qwen-32B ($-4.54$) and GPT-6 Luna ($-3.03$) as preset crops sever layout cues, whereas FoveaFocus lifts GPT-6 Luna to 78.03\% (+6.82 over RegionFocus). Frozen Qwen-8B+FoveaFocus (81.37\%) beats single-pass Qwen-32B and all 4B--8B models (BiGrounder-4B, AA-VL-4B, MAI-UI-8B), while Qwen-32B and GPT-6 Luna with FoveaFocus surpass the 35B specialist duvo-eye-1 (82.94\%).

\subsection{Component ablation}
\label{sec:component-ablations}

\begin{table}[!htbp]
  \centering
  \small
  \setlength{\tabcolsep}{2pt}
  \begin{tabular*}{\columnwidth}{@{\extracolsep{\fill}}lcccr@{}}
    \toprule
    Setting & \shortstack{Stage 1\\Width search} & \shortstack{Stage 2\\Warp} & \shortstack{Stage 3\\Refinement} & Acc.~(\%)\\
    \midrule
    Single draw         &              & $\checkmark$ & $\checkmark$ & 71.66\\
    No warp             & $\checkmark$ &              & $\checkmark$ & 71.73\\
    No refinement       & $\checkmark$ & $\checkmark$ &              & 69.32\\
    \textbf{FoveaFocus} & $\checkmark$ & $\checkmark$ & $\checkmark$ & \textbf{72.30}\\
    \bottomrule
  \end{tabular*}
  \caption{Component ablation of FoveaFocus on ScreenSpot-Pro with Qwen3-VL-8B-Instruct. Without Stage~1 width search (\emph{Single draw}), a single full-screen prediction seeds Stages~2--3.}
  \label{tab:component-ablation}
\end{table}

Table~\ref{tab:component-ablation} ablates the three stages of FoveaFocus on ScreenSpot-Pro with Qwen3-VL-8B-Instruct, reaching 72.30\% with all components active (up from 56.93\% single-pass in Table~\ref{tab:sspro-comparison}). Removing Stage~3 (\emph{No refinement}) causes the sharpest drop to 69.32\% ($-2.98$ points), confirming that undistorted local zoom-in remains essential for tiny controls. Replacing Stage~1 multi-sample exploration with one proposal (\emph{Single draw}) or bypassing Stage~2 (\emph{No warp}) drops accuracy to 71.66\% and 71.73\%, showing complementary gains across dispersed and context-dependent UI elements.

\subsection{Single-view warp vs.\ two-image input}
\label{sec:matched-views}

A natural alternative to Stage~2 warping is feeding two images: the full screenshot for global context plus a magnification-matched local crop. Table~\ref{tab:matched-views} compares this baseline against FoveaFocus on ScreenSpot-Pro with Qwen3-VL-8B-Instruct, sharing identical initial draws, cluster centers, and Stage~3 refinement.

Despite receiving undistorted global and local views, the two-image baseline trails our single-view warp in accuracy (71.92\% vs.\ 72.30\%). Splitting context and detail across disjoint coordinate frames and scales forces the model to implicitly register tiny full-screen regions against zoomed crops when disambiguating repetitive controls; by contrast, our separable warp preserves monotonicity and row/column alignment within one continuous image, keeping distant headers anchored to magnified candidates in place. Dual views also redundantly encode the interface: our warp uses 9.1\% fewer input tokens per task (71.7k vs.\ 78.8k) and lower request time (37.7\,s vs.\ 41.6\,s), cutting Stage~2 queries from 9.7k to 5.8k tokens on average and accounting for nearly the entire token saving.

\begin{table}[H]
  \centering
  \small
  \setlength{\tabcolsep}{2pt}
  \begin{tabular*}{\columnwidth}{@{\extracolsep{\fill}}lrr@{}}
    \toprule
    Metric & Density warp & Full screen + crop\\
    \midrule
    Click accuracy (\%) & \textbf{72.30} & 71.92\\
    Input tokens & \textbf{71,653.63} & 78,799.51\\
    Output tokens & 515.45 & 515.26\\
    Total request time (s) & \textbf{37.73} & 41.57\\
    \bottomrule
  \end{tabular*}
  \caption{Paired comparison between single-view density warping and two-image input (full screen + matched crop) on ScreenSpot-Pro with Qwen3-VL-8B-Instruct. Costs are per-task means across the full pipeline.}
  \label{tab:matched-views}
\end{table}

\subsection{Qualitative analysis}
\label{sec:cases}

\paragraph{Disambiguating visible controls via preserved periphery.}
Local cropping can fail even when all candidate controls remain inside the crop, if the cue distinguishing them lies outside. In Figure~\ref{fig:case-analysis} (``Close the utils file with the \texttt{run\_test} function''), both \texttt{testing\_utils.py} and \texttt{utils.py} expose identical close buttons within the crop, yet cropping cuts off the left breadcrumb (\texttt{testing\_utils.py} $\rhd$ \texttt{run\_test}) indicating which file defines \texttt{run\_test}, causing a misclick on \texttt{utils.py}. At the same focus, our warp magnifies the tab bar while retaining the breadcrumb, guiding the click to \texttt{testing\_utils.py}.

\paragraph{Synergy of width search and local depth.}
Figure~\ref{fig:search-refinement} illustrates how Stages~1 and~3 address the two failure modes from Section~1 (details in Appendix~\ref{app:additional-cases}). On the emulator-settings task (left), five initial draws land on prominent IDE icons, whereas parallel sampling reaches the emulated phone's tiny settings gear. On the screen-recording task (right), the warped view locates the right toolbar control but clicks just outside its box, and Stage~3's undistorted 30\% crop shifts the click 37 pixels inside.

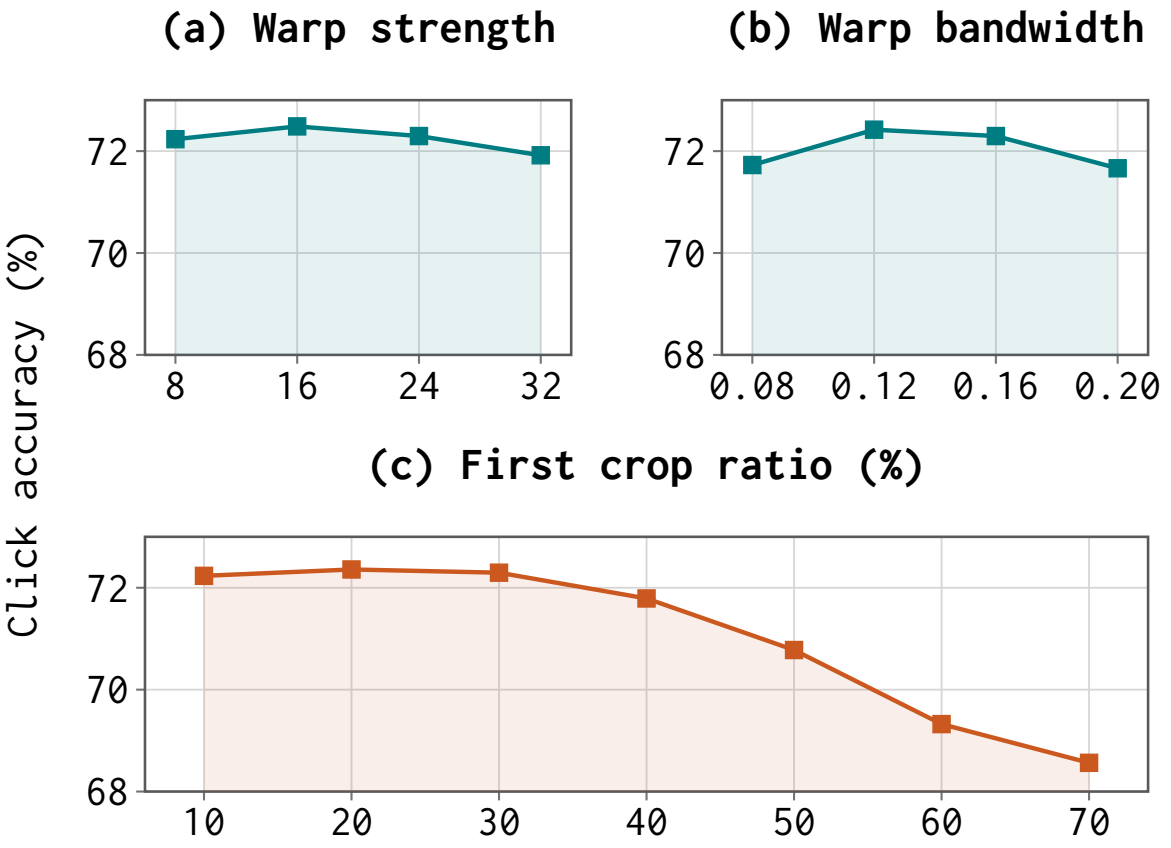
\begin{figure}[!t]
  \centering
\resizebox{\columnwidth}{!}{%
\begin{tikzpicture}[
    x=1bp,y=1bp,inner sep=0pt,outer sep=0pt,
    font=\fontfamily{zi4}\upshape\fontsize{8.8}{10}\selectfont]
  \definecolor{warpTeal}{HTML}{007D82}
  \definecolor{cropOrange}{HTML}{CB581F}
  \pgfplotsset{sweep axis/.style={
    width=82bp,height=49bp,scale only axis,anchor=south west,
    axis lines*=box,xtick pos=bottom,ytick pos=left,tick align=outside,
    axis line style={draw=black!65,line width=.5bp},
    tick style={draw=black!55,line width=.4bp},major tick length=1.7bp,
    xmajorgrids,ymajorgrids,grid style={draw=black!16,line width=.35bp},
    tick label style={font=\fontfamily{zi4}\upshape\fontsize{8.4}{9}\selectfont,inner sep=1.4bp},
    xticklabel={\pgfmathprintnumber[assume math mode=true]{\tick}},
    yticklabel={\pgfmathprintnumber[assume math mode=true]{\tick}},
    title style={font=\fontfamily{zi4}\upshape\bfseries\fontsize{9}{10}\selectfont,
                 at={(axis description cs:.5,1)},anchor=south,yshift=3.5bp},
    ymin=68,ymax=73,ytick={68,70,72},scaled ticks=false,enlargelimits=false,
    y filter/.expression={100*(y/1581)},
  }}
  \newcommand{\sweepseries}[2]{%
    \addplot[sharp plot,draw=none,mark=none,fill=#1,fill opacity=.10]
      coordinates {#2} \closedcycle;
    \addplot[sharp plot,draw=#1,line width=.85bp,line join=miter,
        mark=square*,mark size=1.65bp,mark options={draw=#1,fill=#1,line width=.25bp}]
      coordinates {#2};
  }
  \path[use as bounding box] (0,0) rectangle (224,161);
  \node[rotate=90] at (3,81) {Click accuracy (\%)};

  \begin{axis}[sweep axis,at={(26bp,96bp)},title={(a) Warp strength},
      xmin=6,xmax=34,xtick={8,16,24,32}]
    \sweepseries{warpTeal}{(8,1142) (16,1146) (24,1143) (32,1137)}
  \end{axis}
  \begin{axis}[sweep axis,at={(137bp,96bp)},title={(b) Warp bandwidth},
      xmin=.07,xmax=.21,xtick={.08,.12,.16,.20},xticklabels={0.08,0.12,0.16,0.20}]
    \sweepseries{warpTeal}{(.08,1134) (.12,1145) (.16,1143) (.20,1133)}
  \end{axis}
  \begin{axis}[sweep axis,width=193bp,at={(26bp,12bp)},title={(c) First crop ratio (\%)},
      xmin=6,xmax=74,xtick={10,20,30,40,50,60,70}]
    \sweepseries{cropOrange}{(10,1142) (20,1144) (30,1143) (40,1135) (50,1119) (60,1096) (70,1084)}
  \end{axis}
\end{tikzpicture}%
}
  \caption{\textbf{Hyperparameter sensitivity on ScreenSpot-Pro.} Each sweep varies one parameter on Qwen3-VL-8B-Instruct from the default configuration ($\alpha=24$, $\sigma=0.16$, $r_0=30\%$). Accuracy stays stable across $\alpha$ and $\sigma$, while $r_0$ favors moderate crop windows that balance target coverage and local magnification.}
  \label{fig:parameter-sensitivity}
\end{figure}

\subsection{Hyperparameter sensitivity}
\label{sec:parameter-sensitivity}

\paragraph{Search width.}
On ScreenSpot-Pro with Qwen3-VL-8B-Instruct, $N=1,2,4,8,12$ yields accuracies of 71.66\%, 71.54\%, 72.04\%, 72.30\%, and 72.42\%, respectively. Gains are modest and not strictly monotonic: increasing $N$ from 8 to 12 adds only 0.12 percentage points. We retain $N=8$ by default, nearly matching $N=12$ with four fewer initial draws.

\paragraph{Warp and crop parameters.}
Figure~\ref{fig:parameter-sensitivity} varies one parameter at a time around the defaults. Accuracy remains stable across warp strengths $\alpha$ and bandwidths $\sigma$. Moderate verification crop ratios $r_0$ perform best: overly narrow crops can exclude the target under localization errors, whereas overly wide crops dilute local magnification.

\section{Conclusion}

We presented FoveaFocus, a training-free visual test-time scaling framework unifying parallel width exploration, single-focus foveated resampling, and consistency-gated depth refinement from predicted coordinates alone. Across ScreenSpot-Pro and OSWorld-G on four tested open-weight (7B--32B) and proprietary API backbones, FoveaFocus substantially improves single-pass grounding and outperforms RegionFocus and, where applicable, MVP. Ablations and qualitative analyses confirm the roles of width search, context-preserving warping, and local refinement, offering a simple, model-agnostic recipe for GUI grounding.

\section*{Limitations}

Like other multi-sample test-time scaling frameworks, FoveaFocus incurs additional model calls and latency compared with single-pass prediction, although consistency-gated early stopping reduces redundant zoom queries on unambiguous tasks. In terms of evaluation scope, our experiments cover 7B--32B open-weight models and a cost-efficient non-reasoning API model (GPT-6 Luna) on single-step clickable localization; extending FoveaFocus to flagship reasoning-enabled frontier models, refusal detection, and multi-step interactive agent trajectories is a natural direction for future work.

Methodologically, FoveaFocus relies on initial full-screen sampling to surface candidate regions, so downstream refinement remains bounded when all initial draws converge away from the target. Under a fixed pixel budget, magnifying the focal region also trades off peripheral resolution and can reduce legibility for very fine distant text; adapting warp parameters dynamically to interface layout or incorporating global context into final candidate selection are promising avenues for further improvement.

\section*{Ethical Considerations}

We evaluate predicted click coordinates on publicly released benchmark screenshots without executing live actions or collecting new user data. Because evaluation measures single-step localization within annotated target regions, downstream risks of misclicks in real applications---such as closing the wrong document in a live editor---fall outside this study.

\bibliography{references}

\begin{thebibliography}{35}
\providecommand{\natexlab}[1]{#1}

\bibitem[{Bai et~al.(2025)Bai, Cai, Chen, Chen, Chen, Cheng, Deng, Ding, Gao,
  Ge, Ge, Guo, Huang, Huang, Huang, Hui, Jiang, Li, Li, Li, Li, Lin, Lin, Liu,
  Liu, Liu, Liu, Liu, Liu, Lu, Luo, Lv, Men, Meng, Ren, Ren, Song, Sun, Tang,
  Tu, Wan, Wang, Wang, Wang, Wang, Xie, Xu, Xu, Xu, Yang, Yang, Yang, Yang, Yu,
  Zhang, Zhang, Zhang, Zheng, Zhong, Zhou, Zhou, Zhou, Zhu, and
  Zhu}]{qwen3vl-report}
Shuai Bai, Yuxuan Cai, Ruizhe Chen, Keqin Chen, Xionghui Chen, Zesen Cheng,
  Lianghao Deng, Wei Ding, Chang Gao, Chunjiang Ge, Wenbin Ge, Zhifang Guo,
  Qidong Huang, Jie Huang, Fei Huang, Binyuan Hui, Shutong Jiang, Zhaohai Li,
  Mingsheng Li, and 45 others. 2025.
\newblock \href {https://arxiv.org/abs/2511.21631} {{Qwen3-VL} technical
  report}.
\newblock \emph{arXiv preprint arXiv:2511.21631}.

\bibitem[{{ByteDance Seed}(2025)}]{uitars15}
{ByteDance Seed}. 2025.
\newblock \href {https://huggingface.co/ByteDance-Seed/UI-TARS-1.5-7B}
  {{UI-TARS-1.5-7B}}.
\newblock Model card.

\bibitem[{Chen et~al.(2026)Chen, Liao, Zhong, and Wang}]{mhvf}
Minghua Chen, Xingming Liao, Weiqiang Zhong, and Zhuowei Wang. 2026.
\newblock \href {https://arxiv.org/abs/2610.17792} {{MHVF}: Training-free {GUI}
  grounding via verification-guided multi-hypothesis search}.
\newblock \emph{arXiv preprint arXiv:2610.17792}.

\bibitem[{Cheng et~al.(2024)Cheng, Sun, Chu, Xu, Li, Zhang, and
  Wu}]{cheng-etal-2024-seeclick}
Kanzhi Cheng, Qiushi Sun, Yougang Chu, Fangzhi Xu, Yantao Li, Jianbing Zhang,
  and Zhiyong Wu. 2024.
\newblock \href {https://doi.org/10.18653/v1/2024.acl-long.505} {{S}ee{C}lick:
  Harnessing {GUI} grounding for advanced visual {GUI} agents}.
\newblock In \emph{Proceedings of the 62nd Annual Meeting of the {A}ssociation
  for {C}omputational {L}inguistics (Volume 1: Long Papers)}, pages 9313--9332,
  Bangkok, Thailand. Association for Computational Linguistics.

\bibitem[{Dalal et~al.(2026)Dalal, Vashishtha, Mishra, Kim, Kanda, Ha,
  Lazebnik, Ji, and Jain}]{attwarp}
Dwip Dalal, Gautam Vashishtha, Utkarsh Mishra, Jeonghwan Kim, Madhav Kanda,
  Hyeonjeong Ha, Svetlana Lazebnik, Heng Ji, and Unnat Jain. 2026.
\newblock \href
  {https://proceedings.iclr.cc/paper_files/paper/2026/hash/288b63aa98084366c4536ba0574a0f22-Abstract-Conference.html}
  {Constructive distortion: Improving {MLLMs} with attention-guided image
  warping}.
\newblock In \emph{International Conference on Learning Representations}.

\bibitem[{{Duvo}(2026)}]{duvoeye}
{Duvo}. 2026.
\newblock \href
  {https://huggingface.co/datasets/duvoai/duvo-eye-1-evals/tree/main/osworld-g-refined}
  {{duvo-eye-1} evaluation results}.
\newblock Hugging Face dataset.

\bibitem[{Gou et~al.(2025)Gou, Wang, Zheng, Xie, Chang, Shu, Sun, and
  Su}]{uground}
Boyu Gou, Ruohan Wang, Boyuan Zheng, Yanan Xie, Cheng Chang, Yiheng Shu, Huan
  Sun, and Yu~Su. 2025.
\newblock \href {https://arxiv.org/abs/2410.05243} {Navigating the digital
  world as humans do: Universal visual grounding for {GUI} agents}.
\newblock In \emph{International Conference on Learning Representations}.

\bibitem[{{Intelligence Indeed}(2026)}]{indeedui}
{Intelligence Indeed}. 2026.
\newblock \href {https://github.com/intelligence-indeed/Indeed-UI}
  {{Indeed-UI}}.
\newblock GitHub and ModelScope model release.

\bibitem[{Jiang et~al.(2025)Jiang, Xie, Li, Zu, Li, Qiu, Pei, Ma, Huang, Wang,
  and Liu}]{zoomclick}
Zhiyuan Jiang, Shenghao Xie, Wenyi Li, Wenqiang Zu, Peihang Li, Jiahao Qiu,
  Siqi Pei, Lei Ma, Tiejun Huang, Mengdi Wang, and Shilong Liu. 2025.
\newblock \href {https://arxiv.org/abs/2512.05941} {Zoom in, click out:
  Unlocking and evaluating the potential of zooming for {GUI} grounding}.
\newblock \emph{arXiv preprint arXiv:2512.05941}.

\bibitem[{Li et~al.(2025)Li, Meng, Lin, Luo, Tian, Ma, Huang, and
  Chua}]{screenspotpro}
Kaixin Li, Ziyang Meng, Hongzhan Lin, Ziyang Luo, Yuchen Tian, Jing Ma, Zhiyong
  Huang, and Tat-Seng Chua. 2025.
\newblock \href {https://doi.org/10.1145/3746027.3755688} {{ScreenSpot-Pro}:
  {GUI} grounding for professional high-resolution computer use}.
\newblock In \emph{Proceedings of the 33rd ACM International Conference on
  Multimedia}, pages 8778--8786.

\bibitem[{Liu et~al.(2026{\natexlab{a}})Liu, Fang, Yu, Wang, and
  Chen}]{scalediag}
Chen Liu, Zhen Fang, Xin Yu, Dadong Wang, and Ling Chen. 2026{\natexlab{a}}.
\newblock \href {https://arxiv.org/abs/2611.25297} {{ScaleDiag}: Diagnosing the
  limits of test-time scaling in {GUI} grounding}.
\newblock \emph{arXiv preprint arXiv:2611.25297}.

\bibitem[{Liu et~al.(2026{\natexlab{b}})Liu, Shen, Yu, Liu, Chen, and
  Zhou}]{drsgui}
Yichao Liu, Huawen Shen, Liu Yu, Shiyu Liu, Zeyu Chen, and Yu~Zhou.
  2026{\natexlab{b}}.
\newblock \href
  {https://openaccess.thecvf.com/content/CVPR2026/papers/Liu_DRS-GUI_Dynamic_Region_Search_for_Training-Free_GUI_Grounding_CVPR_2026_paper.pdf}
  {{DRS-GUI}: Dynamic region search for training-free {GUI} grounding}.
\newblock In \emph{Proceedings of the IEEE/CVF Conference on Computer Vision
  and Pattern Recognition}, pages 34606--34616.

\bibitem[{Luo et~al.(2025)Luo, Logeswaran, Johnson, and Lee}]{regionfocus}
Tiange Luo, Lajanugen Logeswaran, Justin Johnson, and Honglak Lee. 2025.
\newblock \href
  {https://openaccess.thecvf.com/content/ICCV2025/html/Luo_Visual_Test-time_Scaling_for_GUI_Agent_Grounding_ICCV_2025_paper.html}
  {Visual test-time scaling for {GUI} agent grounding}.
\newblock In \emph{Proceedings of the IEEE/CVF International Conference on
  Computer Vision}, pages 19989--19998.

\bibitem[{M{\"u}llner(2011)}]{mullner-linkage}
Daniel M{\"u}llner. 2011.
\newblock \href {https://arxiv.org/abs/1109.2378} {Modern hierarchical,
  agglomerative clustering algorithms}.
\newblock \emph{arXiv preprint arXiv:1109.2378}.

\bibitem[{{OpenAI}(2026)}]{gpt6luna}
{OpenAI}. 2026.
\newblock \href {https://platform.openai.com/docs/models} {{GPT-6 Luna}}.
\newblock OpenAI API model release.

\bibitem[{{\"O}zcan(2026)}]{aavl}
Emir {\"O}zcan. 2026.
\newblock \href {https://huggingface.co/emirozcan16/AA-VL-4B} {{AA-VL-4B}:
  Model and {OSWorld-G} evaluation predictions}.
\newblock Hugging Face model release.

\bibitem[{Phoulady and Phoulady(2026)}]{groundcascade}
Adrian Phoulady and Hady~Ahmady Phoulady. 2026.
\newblock \href {https://arxiv.org/abs/2611.13177} {{GroundCascade}: Selective
  second opinions for {GUI} grounding}.
\newblock \emph{arXiv preprint arXiv:2611.13177}.

\bibitem[{Recasens et~al.(2018)Recasens, Kellnhofer, Stent, Matusik, and
  Torralba}]{zoom}
Adri{\`a} Recasens, Petr Kellnhofer, Simon Stent, Wojciech Matusik, and Antonio
  Torralba. 2018.
\newblock \href
  {https://openaccess.thecvf.com/content_ECCV_2018/html/Adria_Recasens_Learning_to_Zoom_ECCV_2018_paper.html}
  {Learning to zoom: A saliency-based sampling layer for neural networks}.
\newblock In \emph{European Conference on Computer Vision}, pages 51--66.

\bibitem[{{ScreenSpot-Pro Team}(2026)}]{sspro-leaderboard}
{ScreenSpot-Pro Team}. 2026.
\newblock \href
  {https://github.com/GUI-Agent/grounding-leaderboard/blob/fd896b543035adc78d49da584753cbc8cdb1959b/results/screenspot_pro.json}
  {{ScreenSpot-Pro} grounding leaderboard}.
\newblock Accessed 25 November 2026.

\bibitem[{Shi et~al.(2026)Shi, Fu, Hu, Su, Wang, Wang, Wu, Zhao, and
  Lei}]{bigrounder}
Dengyao Shi, Tianyu Fu, Fei Hu, Anyang Su, Hanning Wang, Shuo Wang, Minghui Wu,
  Chenxu Zhao, and Zhen Lei. 2026.
\newblock \href {https://arxiv.org/abs/2611.07765} {{BiGrounder}: Bidirectional
  training unlocks the potential of {GUI} grounding}.
\newblock \emph{arXiv preprint arXiv:2611.07765}.

\bibitem[{Snell et~al.(2025)Snell, Lee, Xu, and Kumar}]{snell-test-time}
Charlie Snell, Jaehoon Lee, Kelvin Xu, and Aviral Kumar. 2025.
\newblock \href
  {https://proceedings.iclr.cc/paper_files/paper/2025/hash/1b623663fd9b874366f3ce019fdfdd44-Abstract-Conference.html}
  {Scaling {LLM} test-time compute optimally can be more effective than scaling
  parameters for reasoning}.
\newblock In \emph{International Conference on Learning Representations}.

\bibitem[{Tang et~al.(2026)Tang, Chen, Lu, Chen, Nong, Jiang, Xu, Lu, Xiao,
  Zhuang, and Shen}]{uizoomer}
Fei Tang, Bofan Chen, Zhengxi Lu, Tongbo Chen, Songqin Nong, Tao Jiang, Wenhao
  Xu, Weiming Lu, Jun Xiao, Yueting Zhuang, and Yongliang Shen. 2026.
\newblock \href {https://arxiv.org/abs/2604.14113} {{UI-Zoomer}:
  Uncertainty-driven adaptive zoom-in for {GUI} grounding}.
\newblock \emph{arXiv preprint arXiv:2604.14113}.

\bibitem[{Thavamani et~al.(2021)Thavamani, Li, Cebron, and
  Ramanan}]{thavamani2021fovea}
Chittesh Thavamani, Mengtian Li, Nicolas Cebron, and Deva Ramanan. 2021.
\newblock \href
  {https://openaccess.thecvf.com/content/ICCV2021/papers/Thavamani_FOVEA_Foveated_Image_Magnification_for_Autonomous_Navigation_ICCV_2021_paper.pdf}
  {{FOVEA}: Foveated image magnification for autonomous navigation}.
\newblock In \emph{Proceedings of the IEEE/CVF International Conference on
  Computer Vision}, pages 15539--15548.

\bibitem[{Thavamani et~al.(2023)Thavamani, Li, Ferroni, and
  Ramanan}]{thavamani2023lzu}
Chittesh Thavamani, Mengtian Li, Francesco Ferroni, and Deva Ramanan. 2023.
\newblock \href
  {https://openaccess.thecvf.com/content/CVPR2023/papers/Thavamani_Learning_To_Zoom_and_Unzoom_CVPR_2023_paper.pdf}
  {Learning to zoom and unzoom}.
\newblock In \emph{Proceedings of the IEEE/CVF Conference on Computer Vision
  and Pattern Recognition}, pages 5086--5095.

\bibitem[{{Venus Team} et~al.(2026){Venus Team}, Gao, Gu, Liu, Qiu, Shen, Wen,
  Xia, Xu, Zeng, Zhou, Zhou, Chen, Dai, Dou, Gong, Guo, Guo, Li, Li, Lin, Zhou,
  Zhu, Chen, Guo, Meng, and Wang}]{uivenus15}
{Venus Team}, Changlong Gao, Zhangxuan Gu, Yulin Liu, Xinyu Qiu, Shuheng Shen,
  Yue Wen, Tianyu Xia, Zhenyu Xu, Zhengwen Zeng, Beitong Zhou, Xingran Zhou,
  Weizhi Chen, Sunhao Dai, Jingya Dou, Yichen Gong, Yuan Guo, Zhenlin Guo, Feng
  Li, and 8 others. 2026.
\newblock \href {https://arxiv.org/abs/2602.09082} {{UI-Venus-1.5} technical
  report}.
\newblock \emph{arXiv preprint arXiv:2602.09082}.

\bibitem[{Wang et~al.(2026)Wang, Jing, Wang, Huang, Yang, Liu, and
  Tao}]{adaground}
Bingchao Wang, Yongcheng Jing, Chengyu Wang, Jun Huang, Jie Yang, Wei Liu, and
  Dacheng Tao. 2026.
\newblock \href {https://arxiv.org/abs/2610.36874} {{AdaGround}:
  Token-normalized adaptive zooming with verifier-in-the-loop refinement for
  {GUI} grounding}.
\newblock \emph{arXiv preprint arXiv:2610.36874}.

\bibitem[{Wang et~al.(2023)Wang, Wei, Schuurmans, Le, Chi, Narang, Chowdhery,
  and Zhou}]{wang-self-consistency}
Xuezhi Wang, Jason Wei, Dale Schuurmans, Quoc Le, Ed~Chi, Sharan Narang,
  Aakanksha Chowdhery, and Denny Zhou. 2023.
\newblock \href {https://arxiv.org/abs/2203.11171} {Self-consistency improves
  chain of thought reasoning in language models}.
\newblock In \emph{International Conference on Learning Representations}.

\bibitem[{Wu et~al.(2025)Wu, Chen, Cai, Liu, Ye, Yang, and
  Wang}]{wu-etal-2025-dimo}
Hang Wu, Hongkai Chen, Yujun Cai, Chang Liu, Qingwen Ye, Ming-Hsuan Yang, and
  Yiwei Wang. 2025.
\newblock \href {https://doi.org/10.18653/v1/2025.emnlp-main.1334}
  {{D}i{M}o-{GUI}: Advancing test-time scaling in {GUI} grounding via
  modality-aware visual reasoning}.
\newblock In \emph{Proceedings of the 2025 Conference on Empirical Methods in
  Natural Language Processing}, pages 26246--26256, Suzhou, China. Association
  for Computational Linguistics.

\bibitem[{Xie et~al.(2025)Xie, Deng, Li, Yang, Wu, Chen, Hu, Wang, Xu, Wang,
  Xu, Wang, Sahoo, Yu, and Xiong}]{osworldg}
Tianbao Xie, Jiaqi Deng, Xiaochuan Li, Junlin Yang, Haoyuan Wu, Jixuan Chen,
  Wenjing Hu, Xinyuan Wang, Yuhui Xu, Zekun Wang, Yiheng Xu, Junli Wang, Doyen
  Sahoo, Tao Yu, and Caiming Xiong. 2025.
\newblock \href {https://doi.org/10.52202/085713-0817} {Scaling computer-use
  grounding via user interface decomposition and synthesis}.
\newblock In \emph{Advances in Neural Information Processing Systems},
  volume~38.

\bibitem[{Yang et~al.(2023)Yang, Zhang, Li, Zou, Li, and Gao}]{som}
Jianwei Yang, Hao Zhang, Feng Li, Xueyan Zou, Chunyuan Li, and Jianfeng Gao.
  2023.
\newblock \href {https://arxiv.org/abs/2310.11441} {Set-of-mark prompting
  unleashes extraordinary visual grounding in {GPT-4V}}.
\newblock \emph{arXiv preprint arXiv:2310.11441}.

\bibitem[{Yang et~al.(2026)Yang, Li, Dai, Yang, Luo, Zhao, Hu, Huang, Saha,
  Chen, Xu, Pan, Xiong, and Li}]{gta1}
Yan Yang, Dongxu Li, Yutong Dai, Yuhao Yang, Ziyang Luo, Zirui Zhao, Zhiyuan
  Hu, Junzhe Huang, Amrita Saha, Zeyuan Chen, Ran Xu, Liyuan Pan, Caiming
  Xiong, and Junnan Li. 2026.
\newblock \href
  {https://proceedings.iclr.cc/paper_files/paper/2026/hash/4fb7d5059cdbe2db2b62dcfe14caa658-Abstract-Conference.html}
  {{GTA1}: {GUI} test-time scaling agent}.
\newblock In \emph{International Conference on Learning Representations}.

\bibitem[{Yao et~al.(2026)Yao, Xiong, Zou, Xiong, and Rong}]{autofocus}
Ruilin Yao, Shegnwu Xiong, Tianyu Zou, Shili Xiong, and Yi~Rong. 2026.
\newblock \href {https://arxiv.org/abs/2605.02630} {{AutoFocus}:
  Uncertainty-aware active visual search for {GUI} grounding}.
\newblock \emph{arXiv preprint arXiv:2605.02630}.

\bibitem[{Zhang et~al.(2026{\natexlab{a}})Zhang, Zhang, Wang, Zheng, Cheng,
  Tang, Yan, Zhou, and Lu}]{bami}
Borui Zhang, Bo~Zhang, Bo~Wang, Wenzhao Zheng, Yuhao Cheng, Liang Tang, Yiqiang
  Yan, Jie Zhou, and Jiwen Lu. 2026{\natexlab{a}}.
\newblock \href
  {https://openaccess.thecvf.com/content/CVPR2026/html/Zhang_BAMI_Training-Free_Bias_Mitigation_in_GUI_Grounding_CVPR_2026_paper.html}
  {{BAMI}: Training-free bias mitigation in {GUI} grounding}.
\newblock In \emph{Proceedings of the IEEE/CVF Conference on Computer Vision
  and Pattern Recognition}, pages 34596--34605.

\bibitem[{Zhang et~al.(2026{\natexlab{b}})Zhang, Pan, Zeng, Shen, Meng, and
  Zhu}]{mvp}
Yunzhu Zhang, Zeyu Pan, Zhengwen Zeng, Shuheng Shen, Changhua Meng, and Linchao
  Zhu. 2026{\natexlab{b}}.
\newblock \href
  {https://openaccess.thecvf.com/content/CVPR2026/html/Zhang_MVP_Multiple_View_Prediction_Improves_GUI_Grounding_CVPR_2026_paper.html}
  {{MVP}: Multiple view prediction improves {GUI} grounding}.
\newblock In \emph{Proceedings of the IEEE/CVF Conference on Computer Vision
  and Pattern Recognition}, pages 27482--27492.

\bibitem[{Zhou et~al.(2025)Zhou, Zhang, Tong, Zhang, Chen, Kong, Cai, Liu,
  Wang, Zhou, and Hoi}]{maiui}
Hanzhang Zhou, Xu~Zhang, Panrong Tong, Jianan Zhang, Liangyu Chen, Quyu Kong,
  Chenglin Cai, Chen Liu, Yue Wang, Jingren Zhou, and Steven Hoi. 2025.
\newblock \href {https://arxiv.org/abs/2512.22047} {{MAI-UI} technical report:
  Real-world centric foundation {GUI} agents}.
\newblock \emph{arXiv preprint arXiv:2512.22047}.

\end{thebibliography}
\clearpage
\appendix

\section{Inference Procedure and Implementation}
\label{app:implementation}

Algorithm~\ref{alg:foveafocus} gives the inference steps for one task. Appendix~\ref{app:prompts} gives the prompts and output formats.
\begin{algorithm}[H]
  \caption{FoveaFocus Inference Procedure}
  \label{alg:foveafocus}
  \small
  \raggedright
  \algrenewcommand\algorithmicrequire{\textbf{Input:}}
  \algrenewcommand\algorithmicensure{\textbf{Output:}}
  \algrenewcommand\algorithmicindent{1em}
  \algtext*{EndFor}
  \algtext*{EndIf}
  \begin{algorithmic}[1]
    \Require Screenshot $I \in \mathbb{R}^{H\times W\times 3}$, instruction $s$, frozen model $\mathcal{M}$; hyperparameters $N, T, \tau_c, \alpha, \sigma, r_0, \tau_{\max}, \tau_{\mathrm{local}}, r_1, r_2, r_s$.
    \Ensure Predicted click coordinate $\hat p=(\hat x,\hat y)$ in pixels of $I$.
    \Statex \textbf{Stage 1: Width search}
    \State Sample $P=\{p_i\}_{i=1}^N$ independently from $\mathcal{M}(I,s)$ at temperature $T$.
    \State Normalize $\bar p_i=(1000x_i/W,1000y_i/H)$ and cluster $P$ via complete linkage at threshold $\tau_c$ into size-ranked clusters $\{1,\dots,M\}$ with pixel means $\{c_m\}_{m=1}^M$.
    \Statex \smallskip\textbf{Stage 2: Foveated warp}
    \For{$m = 1,\dots,M$}
      \State Construct 1D maps $F_x, F_y$ around $(c_{m,x}/W,c_{m,y}/H)$ with $(\alpha,\sigma)$ and render $\widetilde I_m$ via Eqs.~\eqref{eq:rho}--\eqref{eq:resample}.
      \State Query $\mathcal{M}(\widetilde I_m,s)$ greedily ($T=0$) for $(\hat u_m,\hat v_m)\in[0,1]^2$ and map back $w_m=\bigl(W F_x^{-1}(\hat u_m), H F_y^{-1}(\hat v_m)\bigr)$ via Eq.~\eqref{eq:point}.
    \EndFor
    \Statex \smallskip\textbf{Stage 3: Adaptive refinement}
    \For{$m = 1,\dots,M$}
      \State $q_m \gets \textsc{Zoom}(I, w_m, r_0, s)$
    \EndFor
    \State Let $m^\star$ be the top-ranked valid cluster ($w^\star=w_{m^\star}, q^\star=q_{m^\star}$); compute $D_{\max}$ and $D_{\mathrm{local}}$ via Eqs.~\eqref{eq:dmax}--\eqref{eq:drf}.
    \If{$D_{\max} \le \tau_{\max}$ \textbf{and} $D_{\mathrm{local}} \le \tau_{\mathrm{local}}$}
      \State \Return $\hat p \gets q^\star$
    \EndIf
    \For{$r \in (r_1, r_2)$}
      \For{each valid cluster $m$}
        \State $q_m \gets \textsc{Zoom}(I, q_m, r, s)$
      \EndFor
    \EndFor
    \State \Return $\hat p \gets \textsc{Select}\bigl(I, \{q_m\}, r_s, s\bigr)$
  \end{algorithmic}
  \smallskip
  \noindent \textsc{Zoom} queries $\mathcal{M}$ greedily ($T=0$) on an $r$-scale crop centered at the input coordinate and projects the prediction back to $I$; \textsc{Select} queries $\mathcal{M}$ greedily on an $r_s$-scale cursor-marked contact sheet. Boundary clipping, invalid-output filtering, and budget-cap fallbacks follow Section~\ref{app:implementation}.
\end{algorithm}

\begin{figure}[!t]
  \centering
\begin{tikzpicture}[x=5.75cm,y=1.0cm,inner sep=1pt,
    font=\fontfamily{ptm}\upshape\fontsize{9}{10}\selectfont]
  \definecolor{scaleBlue}{HTML}{365FBD}
  \definecolor{scaleTeal}{HTML}{007D82}
  \foreach \tick in {0,1,2} {
    \draw[black!17,line width=0.3pt] (0,\tick) -- (1,\tick);
    \node[anchor=east,xshift=-2pt] at (0,\tick) {\tick};
  }
  \draw[black!55] (0,2.55) -- (0,0) -- (1,0);
  \foreach \position/\tick in {0/0,0.25/0.25,0.5/0.5,0.75/0.75,1/1} {
    \draw[black!55] (\position,0) -- ++(0,-0.06);
    \node[anchor=north,yshift=-2pt] at (\position,0) {\tick};
  }
  \node[rotate=90] at (-0.12,1.3) {Local scale};
  \node[anchor=north] at (0.5,-0.43) {Position on the original axis};
  \draw[black!55,densely dotted,line width=1.05pt] (0,1) -- (1,1);
  \foreach \strength/\ink/\pattern in {4/scaleBlue/dashed,24/scaleTeal/solid} {
    \draw[\ink,\pattern,line width=1.08pt]
      plot[domain=0:1,samples=100,variable=\t]
      (\t,{(1+\strength*exp(-((\t-.5)^2)/.0512))/(1+\strength*.400347)});
  }
  \foreach \left/\title/\ink/\pattern in {
      0/Uniform/black!55/densely dotted,
      0.31/Strength 4/scaleBlue/dashed,
      0.68/Strength 24/scaleTeal/solid} {
    \draw[\ink,\pattern,line width=1.08pt] (\left,2.77) -- ++(.075,0);
    \node[anchor=west] at (\left+.085,2.77) {\title};
  }
\end{tikzpicture}
  \caption{\textbf{Axis-wise local magnification profile.} Shown for a focus at $\xi_a=0.5$ and default bandwidth $\sigma=0.16$. Unlike uniform sampling ($F'_a(t)=1$), the default strength $\alpha=24$ expands the focal neighborhood ($F'_a(t)>1$) while smoothly compressing the periphery so that each curve integrates to one.}
  \label{fig:axis}
\end{figure}
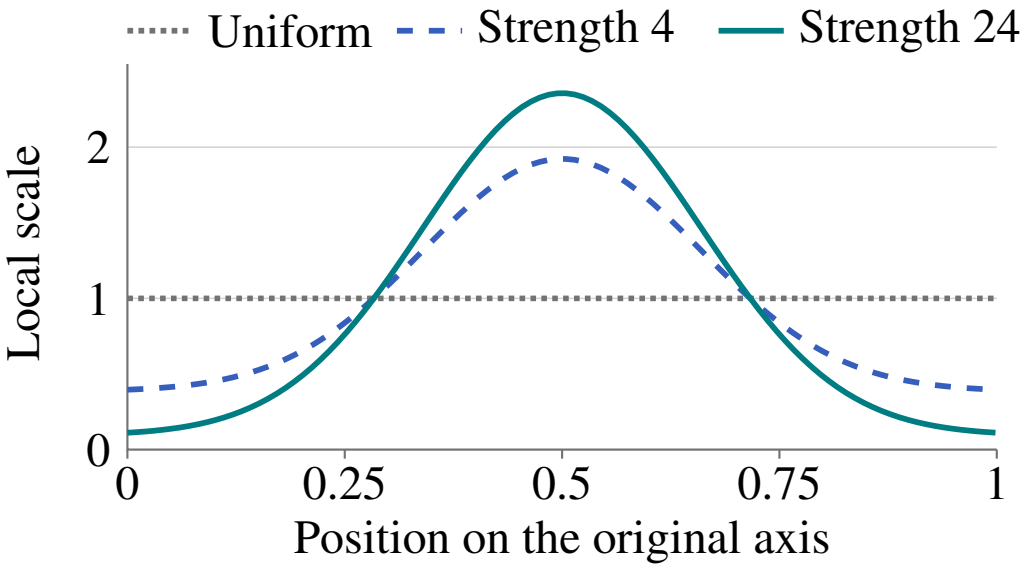

\paragraph{View construction.}
The $N$ initial direct full-screen views ($N=8$ by default) are resized with Lanczos resampling to the nearest 32-pixel-aligned dimensions preserving aspect ratio within an $8{,}388{,}608$-pixel cap. Invalid or out-of-bounds predictions are discarded in Stages~1--2; complete-linkage clustering at $\tau_c=10$ retains singleton clusters and breaks size ties lexicographically by normalized center coordinates. For each cluster warp, we integrate the 1D density on $1{,}025$ equally spaced nodes by the trapezoid rule and invert the resulting cumulative lookup table by piecewise-linear interpolation (Figure~\ref{fig:axis} plots the resulting local scale $F'_a(t)$); dividing a reported $[0,1000)^2$ click $(u_m,v_m)$ by $1{,}000$ gives $(\hat u_m,\hat v_m)\in[0,1)^2$, and the same table maps source pixels and inverse-maps predictions back to continuous original coordinates. Warped views use bilinear interpolation with replicated borders and the same 32-pixel alignment and $8{,}388{,}608$-pixel cap. Smaller screenshots are not upscaled to this cap.

\paragraph{Local image preparation.}
For the initial local crop-and-zoom stage ($r_0=0.30$), the original screenshot is first resized to a standard viewport between $3{,}136$ and $12{,}845{,}056$ pixels (aligned to 32 pixels) using bicubic interpolation. The $r_0$ window is shifted inward at screen edges to retain its requested span and upsampled back to the viewport scale with Lanczos resampling while preserving aspect ratio; identical crop windows on the same viewport are deduplicated across branches, and $D_{\mathrm{local}}$ is measured relative to $w^\star$ even when border shifting translates the crop window (remaining enforced when $|P|=1$ gives $D_{\max}=0$). For the subsequent refinement rounds ($r_1=0.40$ and $r_2=0.16$, corresponding to half-widths $200$ and $80$ in $0$--$1000$ normalized units), each crop is clipped at the original screen boundaries and resized with Lanczos resampling to fit within $1{,}048{,}576$ display pixels (32-pixel aligned). For a crop with original pixel bounds $(l,t,r,b)$, a reported normalized point $(u_m,v_m)\in[0,1000)^2$ maps back to
\begin{align*}
 x&=l+(u_m/1000)(r-l),\\
 y&=t+(v_m/1000)(b-t).
\end{align*}
Each refinement round recenters the next crop on the original screenshot. For final selection, the 15\% crops are clipped at screen boundaries and resized with Lanczos interpolation. They occupy a grid of 1,024-pixel-wide columns with enough height for the tallest resized crop and its header. The initial candidate order is deterministically shuffled, and later predictions inherit that branch order while receiving new IDs. Each tile displays its candidate ID in the header and a white, black-outlined cursor at the click. The selector receives the instruction and the contact sheet, capped at $8{,}388{,}608$ pixels, and a JSON schema restricts the answer to the listed IDs. The selected ID retrieves its stored floating-point coordinate on the original screen.

\begin{table}[t]
  \centering
  \small
  \begin{tabular*}{\columnwidth}{@{\extracolsep{\fill}}lrr@{}}
    \toprule
    Pipeline stage & Temp. & Max tokens\\
    \midrule
    Initial direct draws ($N=8$) & 1.0 & 1,024\\
    Per-cluster warped views & 0 & 1,024\\
    Local crop-and-zoom ($r_0$) & 0 & 1,024\\
    Single-step fallback selection & 0 & 512\\
    Refinement queries ($r_1, r_2$) & 0 & 1,024\\
    Conditional final selection & 0 & 512\\
    \bottomrule
  \end{tabular*}
  \caption{Decoding parameters (sampling temperature and maximum generated tokens) across pipeline stages.}
  \label{tab:decode}
\end{table}

\paragraph{Decoding, budget, and failures.}
Table~\ref{tab:decode} gives the temperatures and output token caps. The $N$ initial direct full-screen draws use stochastic sampling at $T=1.0$, while all downstream calls---per-cluster warped views, $r_0$ local crop-and-zoom, $r_1/r_2$ refinements, and cursor-sheet selection---use greedy decoding ($T=0$). Shared decoding settings are top-$p$ $0.8$, top-$k$ $20$, presence penalty $1.5$, and repetition penalty $1.0$. Open-weight single-pass baselines use one $T=1.0$ full-screen draw under the same decoding settings and $8{,}388{,}608$-pixel cap. The adaptive refinement stage ($r_1/r_2$ rounds and final selection) is capped at 16 request attempts and $64{,}000$ visual tokens per task, verified prior to each request against the serving endpoint's tokenizer and vision-processor image grid. A failed refinement round retains the branch's previous valid coordinate. If the terminal selector outputs a malformed ID, we fall back to the first displayed candidate. Budget exhaustion or an empty eligible local pool returns the precomputed single-step crop-and-select fallback. Requests with persistent communication failures remain queued for resumption, and prior failed attempts are charged to the refinement budget using their pre-request visual token estimate.

\paragraph{Scoring public OSWorld-G predictions.}
To compute the OSWorld-G capability breakdowns in Table~\ref{tab:osworld-comparison}, we intersect the \href{https://github.com/xlang-ai/OSWorld-G/blob/daa6bd8e0e629f0917ad2984df930bf0bd967540/benchmark/classification_result.json}{capability ID lists} with the 510 clickable targets \citep{osworldg} and score released predictions for \href{https://huggingface.co/emirozcan16/AA-VL-4B/blob/ae6f97338e25c5414aad2623f7c16123d0ee475d/osworld_g_predictions.jsonl}{AA-VL-4B} \citep{aavl} (counting one task with an empty refined instruction, where AA-VL predicted on the original wording, as a miss), \href{https://github.com/Tongyi-MAI/MAI-UI/blob/main/MAI-UI/evaluation/grounding/output_local/OS_G_Refine.json}{MAI-UI-8B (local)} \citep{maiui}, and \href{https://huggingface.co/datasets/duvoai/duvo-eye-1-evals/tree/main/osworld-g-refined}{duvo-eye-1} \citep{duvoeye}. For BiGrounder-4B, full-set denominators (261, 330, 253, 149; \citealp{osworldg}) and rounded rates in \citet[Table~H.2]{bigrounder} uniquely determine 202, 253, 195, and 84 hits (392 overall), all on clickable targets since correct refusals are zero.

\section{Grounding and selection prompts}
\label{app:prompts}

In the templates below, \(s\) stands for the benchmark instruction, inserted verbatim, and \(L\) for the comma-separated IDs printed on the current contact sheet. Both Qwen3-VL checkpoints (8B and 32B) share the same prompting and selection templates; the supplementary code provides the full request messages, ordered image and text blocks, and candidate selection schema. Below we reproduce the task wording and summarize the tool declarations.

\paragraph{Qwen on the full screen, the warp, and the two later crops.}
The initial draws, per-cluster warps, and \(r_1\) and \(r_2\) crops use the single-click prompt from the \href{https://github.com/likaixin2000/ScreenSpot-Pro-GUI-Grounding/blob/main/models/qwen3vl.py}{ScreenSpot-Pro Qwen3-VL evaluator} \citep{screenspotpro}. Its system message begins as follows.

\begin{quote}\small\raggedright
You are a helpful assistant. The user will give you an instruction, and you MUST left click on the corresponding UI element via tool call. If you are not sure about where to click, guess a most likely one.
\end{quote}

The message then declares a \texttt{computer\_use} tool with a single action, \texttt{left\_click}. It describes a \texttt{1000x1000} screen and asks for the cursor tip in the center of the element. The user message consists of the current image followed by \(s\), with no added text. The expected response has the following form, where \(x\) and \(y\) are measured on the displayed view.

\begin{quote}\small\raggedright\ttfamily
\textless tool\_call\textgreater\\
\{\textquotedbl name\textquotedbl: \textquotedbl computer\_use\textquotedbl,\\
\textquotedbl arguments\textquotedbl: \{\textquotedbl action\textquotedbl: \textquotedbl left\_click\textquotedbl,\\
\textquotedbl coordinate\textquotedbl: [\(x\), \(y\)]\}\}\\
\textless/tool\_call\textgreater
\end{quote}

\paragraph{Qwen on the first local crop (\(r_0\)).}
The system message begins with \textquotedblleft You are a helpful assistant.\textquotedblright{} A second text block declares the general desktop \texttt{computer\_use} tool, including mouse, keyboard, scroll, wait, and termination actions, with a \texttt{1000x1000} screen. The user message supplies the upsampled crop first, followed by this text.

\begin{quote}\small\raggedright
For this zoomed-in screenshot, identify the precise point that best matches the instruction: \textquotedbl\(s\)\textquotedbl. Coordinate-interface convention: the tool coordinate must be a two-number [x,y] point normalized to 0..1000 separately along image width and height. Return the normal computer\_use tool call, not image pixel coordinates.
\end{quote}

This round accepts a single tool-call block with two finite numeric coordinates in \([0,1000]\). The crop dimensions and viewport transform map that point back to the original image.

\paragraph{Selection by candidate ID.}
The saved fallback at \(r_0\) and the terminal selector after \(r_2\) use the same contact-sheet template. The fallback selects directly when it has one candidate. Terminal selection, when reached with a nonempty pool, also presents a singleton to the model. The user message places the following text first and the cursor-marked contact sheet second.

\begin{quote}\small\raggedright
Original GUI instruction: \(s\)\par
This single image is a contact sheet of 15\% local crops from the same screenshot. ONLY the tile headers identify candidates. Each tile contains one added white mouse-arrow marker with a black outline. There are no labels beside the markers. The executable click point is the UPPER-LEFT POINTED TIP of the added mouse arrow, not its center, body, tail or the tile-header text. Inspect the target at that tip and its surroundings.\par
Available candidate IDs: \(L\)\par
Choose ONE of the listed existing executable click points for the original GUI instruction. Check target identity (including the requested panel or object) and whether the exact mouse-cursor TIP is inside the target's clickable region. IDs, order and previous judgments are not correctness evidence. Some candidates can overlap or the arrow body can cover a small element. Choose the candidate point that best matches the instruction, even if none is perfect. You MUST select a listed candidate ID. No abstention or keep action is available. Do not generate or adjust coordinates. Return JSON only, exactly:\par
{\ttfamily\{\textquotedbl decision\textquotedbl:\textquotedbl select\textquotedbl,\allowbreak\textquotedbl element\_id\textquotedbl:\allowbreak\textquotedbl\textless one listed ID\textgreater\textquotedbl\}.}
\end{quote}

A strict JSON schema restricts \texttt{element\_id} to the listed candidate IDs \(L\); candidate shuffling, ID assignment, and coordinate lookup follow Appendix~\ref{app:implementation}.

\paragraph{UI-TARS interface.}
For UI-TARS-1.5-7B, each point-localization request
pairs the current image with the following user prompt:

\begin{quote}
\small\ttfamily
Output only the coordinate of one point in your response.
What element matches the following task: \{instruction\}
\end{quote}

Here, \texttt{\{instruction\}} is replaced with the
original task instruction. The model-specific grounding
adapter converts the returned point from resized-image
pixel coordinates to the common $[0,1000)^2$ coordinate
frame used by FoveaFocus. The inference logs retain
the actual input messages, native model replies, and
adapter-converted predictions. For contact-sheet
selection, UI-TARS uses the same candidate-ID prompt
as Qwen.

\paragraph{GPT-6 Luna interface.}
For GPT-6 Luna (\texttt{gpt-6-luna}, evaluated with reasoning effort set to \texttt{none}), every point-localization query sends the image at \texttt{detail="high"} under the following system message:

\begin{quote}\small\raggedright
Locate the user-requested GUI element in the screenshot. Reply only with one JSON object containing integer fields x and y, with no explanation. Choose a single point inside the target, preferably near its center. Normalize x and y independently to 0 through 999 over the entire screenshot, measured from the left and the top respectively. If uncertain, give your best estimate.
\end{quote}

Following RegionFocus \citep{regionfocus}, the user message supplies the displayed view first, followed by \textquotedblleft Output the most relevant point in the image corresponding to the instruction \textquotedbl\(s\)\textquotedbl{} with grounding.\textquotedblright{} on the full screen, warped views, and \(r_1, r_2\) crops, or \textquotedblleft For this zoomed-in screenshot, identify the precise point that best matches the instruction: \textquotedbl\(s\)\textquotedbl.\textquotedblright{} on the first local crop (\(r_0\)). Point queries enforce a strict JSON schema returning {\ttfamily\{\textquotedbl x\textquotedbl:\,\textless int\textgreater,\,\textquotedbl y\textquotedbl:\,\textless int\textgreater\}} in \(\{0,\dots,999\}^2\), mapped into the shared \([0,1000)^2\) coordinate frame; contact-sheet selection uses the same candidate-ID prompt and strict JSON schema as above. Transient rate-limit or transport errors are retried with backoff, whereas API \texttt{content\_filter} blocks or refusals are treated as invalid predictions under Appendix~\ref{app:implementation} without excluding any task (counted as misses if no valid coordinate is produced).

\section{Additional Qualitative Cases and Trace Details}
\label{app:additional-cases}
\begingroup
\fontfamily{ptm}\upshape\selectfont
\renewcommand{\ttdefault}{zi4}
\newcommand{\additionalCaseRow}[3]{%
  \begin{minipage}[c]{0.26\linewidth}
    \raggedright\small #1
  \end{minipage}\hfill
  \begin{minipage}[c]{0.72\linewidth}
    \includegraphics[width=\linewidth,trim={#2},clip]{figures/cases/#3}%
  \end{minipage}\par}
\newcommand{\additionalWidthRow}[4]{%
  \begin{minipage}[c]{0.26\linewidth}
    \raggedright\small #1
  \end{minipage}\hfill
  \begin{minipage}[c]{0.72\linewidth}
    \includegraphics[viewport=5.04 71.17 309.84 242.77,clip,width=.53\linewidth]{figures/cases/#2}\hfill
    \includegraphics[viewport=351.19 76.51 592.39 237.31,clip,width=.42\linewidth]{figures/cases/#2}\par\smallskip
    \begin{tikzpicture}[baseline=(drawlabel.base),x=0.56cm,font=\fontfamily{zi4}\upshape\fontsize{9}{10}\selectfont\bfseries]
      \node[anchor=east] (drawlabel) at (.65,0) {Draw};
      \foreach \k in {1,...,8} {
        \ifnum\k<#3 \def\drawTone{casemiss}\else\def\drawTone{casehit}\fi
        \node[fill=\drawTone,text=white,rounded corners=1pt,minimum width=11pt,inner sep=1.1pt] at (\k,0) {\k};
      }
    \end{tikzpicture}\hfill{\small\bfseries #4/8 hits}
  \end{minipage}\par}

\begin{figure*}[!t]
  \centering
  \hfill\begin{minipage}{.72\linewidth}
    \makebox[.53\linewidth][l]{\small\bfseries Full screen}\hfill
    \makebox[.42\linewidth][l]{\small\bfseries Target detail}
  \end{minipage}\par\smallskip
  \additionalWidthRow{\textbf{Windows}\\Change Bluetooth status.}
    {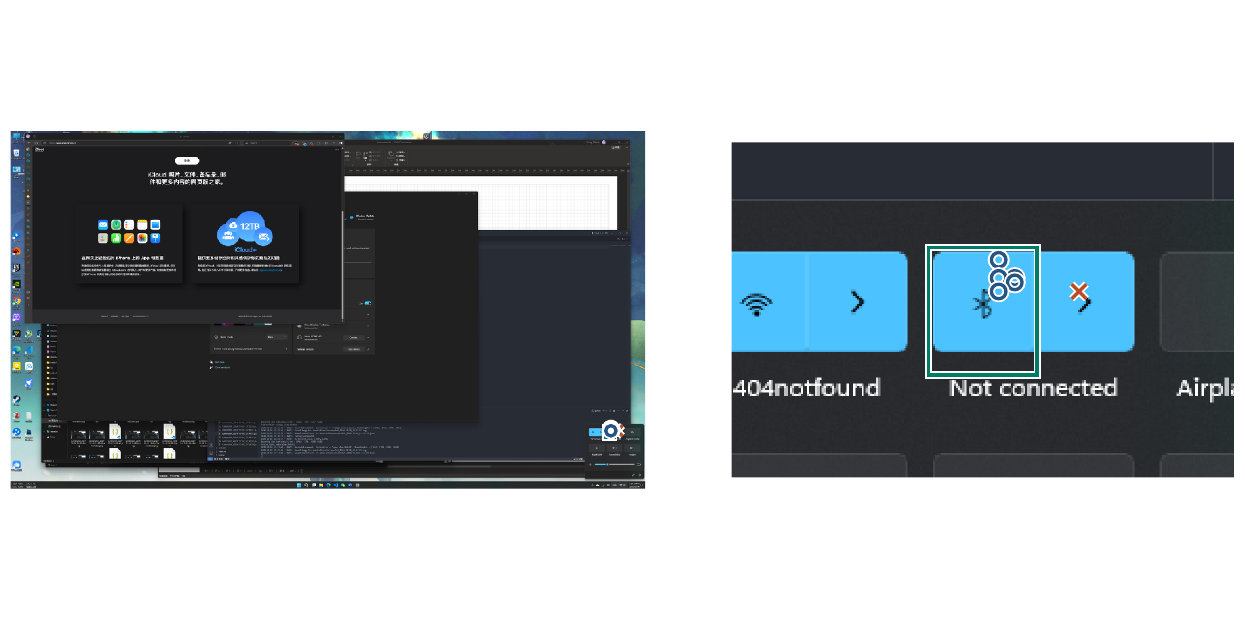}{2}{7}
  \caption{\textbf{Recovering from an initial full-screen miss via parallel width sampling.} The first full-screen draw clicks the adjacent detail arrow (orange cross), whereas all seven subsequent draws land inside the annotated Bluetooth toggle (blue circles; numbered strip indicates draw outcomes).}
  \label{fig:extra-width}
  \vspace{-6pt}
\end{figure*}

\begin{figure*}[!t]
  \centering
  \hfill\begin{minipage}{0.72\linewidth}
    \makebox[0.45\linewidth][c]{\small\bfseries Warped-view click}\hfill
    \makebox[0.45\linewidth][c]{\small\bfseries After the 30\% crop}
  \end{minipage}\par\smallskip
  \additionalCaseRow{\textbf{AutoCAD}\\Lock the foundation layer.}
    {0 33bp 0 50bp}{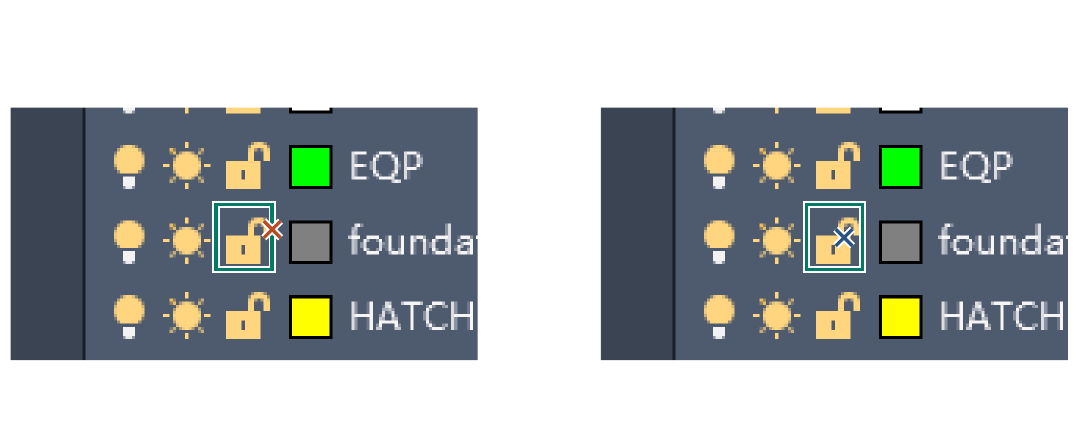}
  \smallskip
  \additionalCaseRow{\textbf{Linux}\\Collapse the \texttt{pkgs} folder.}
    {0 33bp 0 50bp}{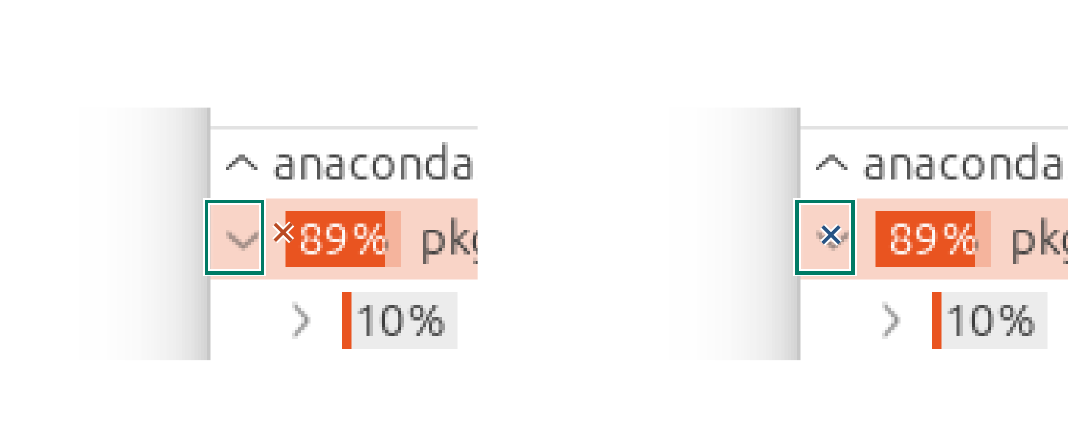}
  \caption{\textbf{Correcting near-miss warped predictions via Stage~3 local verification.} Each pair shows the same original-screen neighborhood before (left) and after (right) the undistorted 30\% crop. The top-ranked cluster's warped click (orange cross, initially 0.01 and 1.90 normalized $[0,1000]$ units outside the target box from top to bottom) shifts by 2.86 and 3.97 units into the annotated control (blue cross).}
  \label{fig:extra-local}
  \vspace{-8pt}
\end{figure*}
\endgroup

Figures~\ref{fig:extra-width} and~\ref{fig:extra-local} provide additional qualitative examples across operating-system and CAD interfaces under the default ScreenSpot-Pro configuration \citep{screenspotpro}, complementing the VS Code and Android Studio traces in Figures~\ref{fig:case-analysis} and~\ref{fig:search-refinement}.

\paragraph{Main-text trace details.}
Figures~\ref{fig:case-analysis} and~\ref{fig:search-refinement} visualize predictions from the same default ScreenSpot-Pro evaluation. In Figure~\ref{fig:case-analysis}, both the local crop and the single-focus warp are centered on the same Stage-1 cluster focus $(1170.6,112.5)$ on the $2560\times1664$ screen: the crop prediction clicks \texttt{utils.py} at $(1172.7,111.8)$, whereas the warped-view prediction hits \texttt{testing\_utils.py} at $(728.1,114.3)$. In Figure~\ref{fig:search-refinement} (left), the eight full-screen draws form five clusters: five draws land on IDE controls and three form the emulated-phone cluster whose refined prediction is selected. In Figure~\ref{fig:search-refinement} (right), the top-ranked cluster's warped prediction at $(1933.3,1041.2)$ shifts to $(1970.1,1037.9)$ on the original $3840\times2160$ screen after the 30\% local verification crop---one of 18 tasks where a branch within 10 normalized units of the target box moved inside after a shift of at most 10 units.

\end{document}